\documentclass[10pt,twocolumn,letterpaper]{article}
\PassOptionsToPackage{table}{xcolor}
\usepackage[pagenumbers]{cvpr}
\usepackage{xcolor}

\usepackage[T1]{fontenc}
\usepackage[utf8]{inputenc}

\usepackage{amsmath,amssymb,booktabs,graphicx,tabularx,array}

\usepackage{url,pifont}
\usepackage{pgfplots}
\usepackage{longtable,tcolorbox,needspace,caption}
\usepackage{multirow}
\usetikzlibrary{arrows.meta,positioning}
\tcbuselibrary{breakable}
\definecolor{cvprblue}{rgb}{0.21,0.49,0.74}
\usepackage[breaklinks,colorlinks,allcolors=cvprblue,hypertexnames=false]{hyperref}

\pgfplotsset{compat=1.18}
\newcolumntype{Y}{>{\raggedright\arraybackslash}X}
\definecolor{DraftInk}{HTML}{536A80}
\definecolor{PlaceholderRule}{HTML}{BDC8D2} 
\definecolor{GainGreen}{HTML}{2E9E44}
\definecolor{LossRed}{HTML}{C43B3B}
\definecolor{TableHead}{HTML}{F2F3F4}
\definecolor{TableBand}{HTML}{EDF3F8}
\definecolor{TableAccent}{HTML}{20586B}
\definecolor{TableGain}{HTML}{263D52}
\definecolor{TableLoss}{HTML}{222222}
	\definecolor{StateTint}{HTML}{E9EEF5}
\definecolor{IdentityTint}{HTML}{EEEAF3}
\definecolor{RelationTint}{HTML}{F5EBED}
\definecolor{CompositionTint}{HTML}{E8F1ED}
\newcommand{\sparecoSFT}{\mbox{SpaReCo-3B-SFT}}
\newcommand{\sparecoSFTL}{\mbox{SpaReCo-3B-SFT (L)}}
\newcommand{\sparecoCoT}{\mbox{SpaReCo-3B-CoT}}
\newcommand{\sparecoRL}{\mbox{SpaReCo-3B-RL}}

\title{Recognition Gains, Compositional Gaps: Rethinking Spatial Reasoning in Vision-Language Models}
\author{%
  Minghong Wei\quad Pu Cao\quad Longteng Zhang\quad Qing Song\quad
  Lu Yang\thanks{Corresponding author: Lu Yang (\texttt{soeaver@bupt.edu.cn}).}\\
  {\normalfont School of Intelligent Engineering and Automation}\\
  {\normalfont Beijing University of Posts and Telecommunications, Beijing 100082, China}\\
  {\normalfont\texttt{wmh0517@bupt.edu.cn}\quad\texttt{caopu@bupt.edu.cn}\quad\texttt{zhanglongteng@bupt.edu.cn}}\\
  {\normalfont\texttt{priv@bupt.edu.cn}\quad\texttt{soeaver@bupt.edu.cn}}}
\date{}

\begin{document}
\raggedbottom
\maketitle
\begin{abstract}
Spatial reasoning requires vision-language models to recognize spatial
attributes and coordinate them to satisfy multiple constraints.
However, individual-task accuracy offers limited insight into the relationship
between recognition and composition, or whether recognition gains translate
into better compositional reasoning.
We introduce \textbf{SpaReCo-Bench} (\textbf{Spa}tial \textbf{Re}cognition and \textbf{Co}mposition),
which organizes 14 tasks and 24,992 test questions around shared visual
inputs to systematically evaluate spatial recognition and composition.
The benchmark pairs attribute and joint-state judgments on the same views,
varies target requirements within fixed candidate galleries, and specifies
identical transformations through verbal instructions and demonstrations on
other objects to test attribute composition, condition following, and
transformation transfer.
Evaluation of general-purpose and spatially tuned models reveals a disconnect
between recognition and composition: correct attribute judgments can accompany
incorrect joint answers, and correct object identification can coexist with
state selections that violate the requirements.
Spatial training corrects some compositional errors, but improvements in
attribute recognition do not consistently yield correct joint judgments.
By evaluating related answers on the same instances, SpaReCo-Bench exposes
constraint violations hidden by individual-task accuracy and characterizes
the gap between recognition gains and compositional success.
Benchmark, dataset, and code will be available.
\end{abstract}

\section{Introduction}
\label{sec:introduction}
General-purpose vision-language models (VLMs) can answer visual questions
and follow instructions grounded in images~\citep{bai2025qwen25vl,qwen3.5,zhu2025internvl3,li2024llavaonevision,wu2024deepseekvl2,thudm2024glmedge}.
Yet complex spatial reasoning requires combining object attributes, spatial
relations, and reference frames, and current models still struggle with
tasks that integrate multiple spatial abilities~\citep{zhang2025sphere,gong2026space10}.
Consistent decisions under multiple spatial constraints are essential for
robotic manipulation and augmented-reality interaction~\citep{driess2023palm,song2025robospatial}.
EgoOrient~\citep{jung2025egoorient} targets the orientation judgments that
such interactions require.
Evaluating these capabilities requires relating attribute recognition to
compositional judgments on the same instances, so that individual-task
performance can be examined alongside success under the combined requirements.

\begin{figure}[t]
\centering
\includegraphics[width=\linewidth]{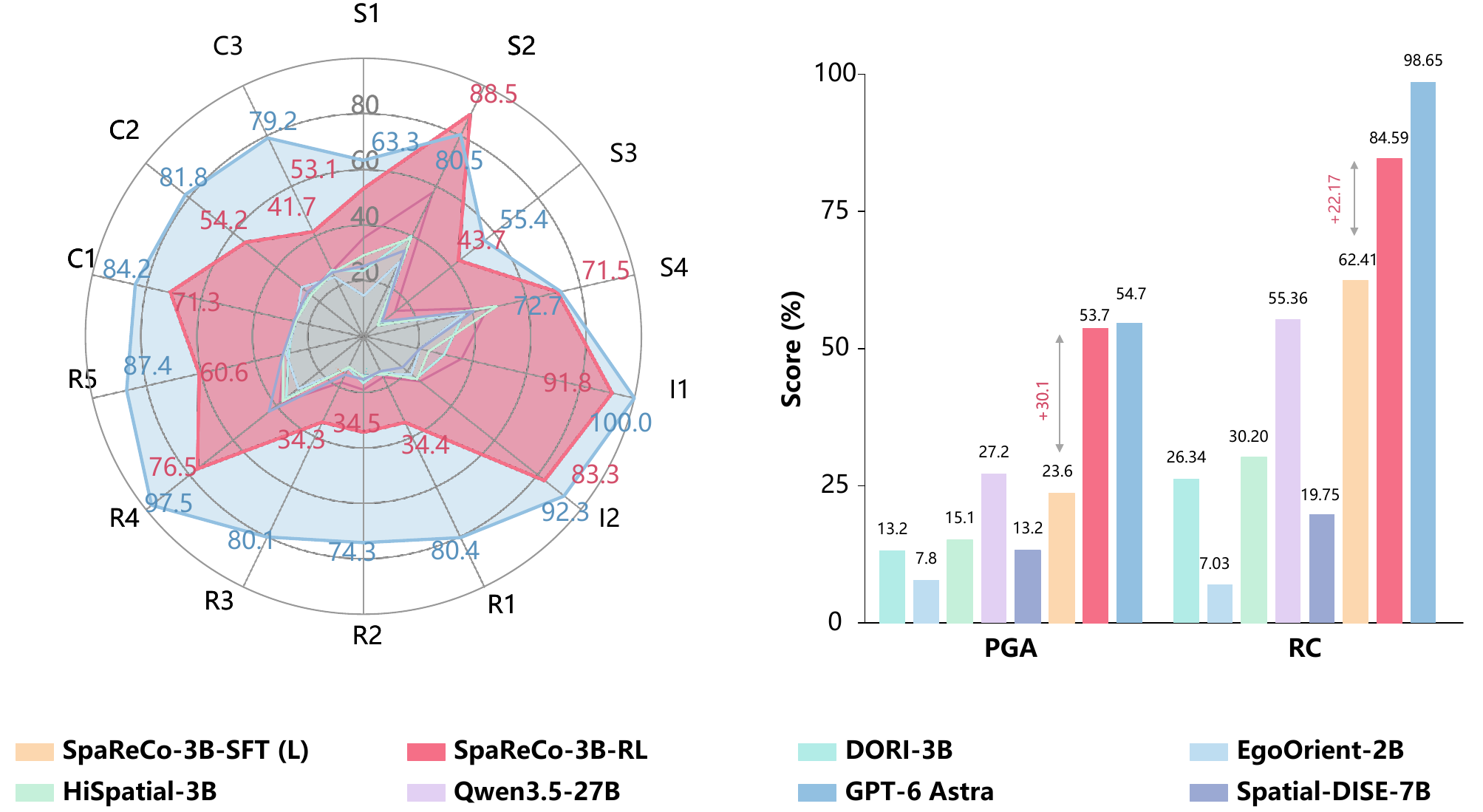}
\caption{Accuracy across 14 spatial tasks (left) and scores on
S1--S3 question groups (right). Partial Group Accuracy (PGA) is the
share of views with at least two correct answers. Reasoning Consistency
(RC) is the share with both S1 and S2 correct among S3-correct views.}
\label{fig:head-profile}
\end{figure}

\begin{figure*}[!t]
  \centering
  \includegraphics[width=\linewidth]{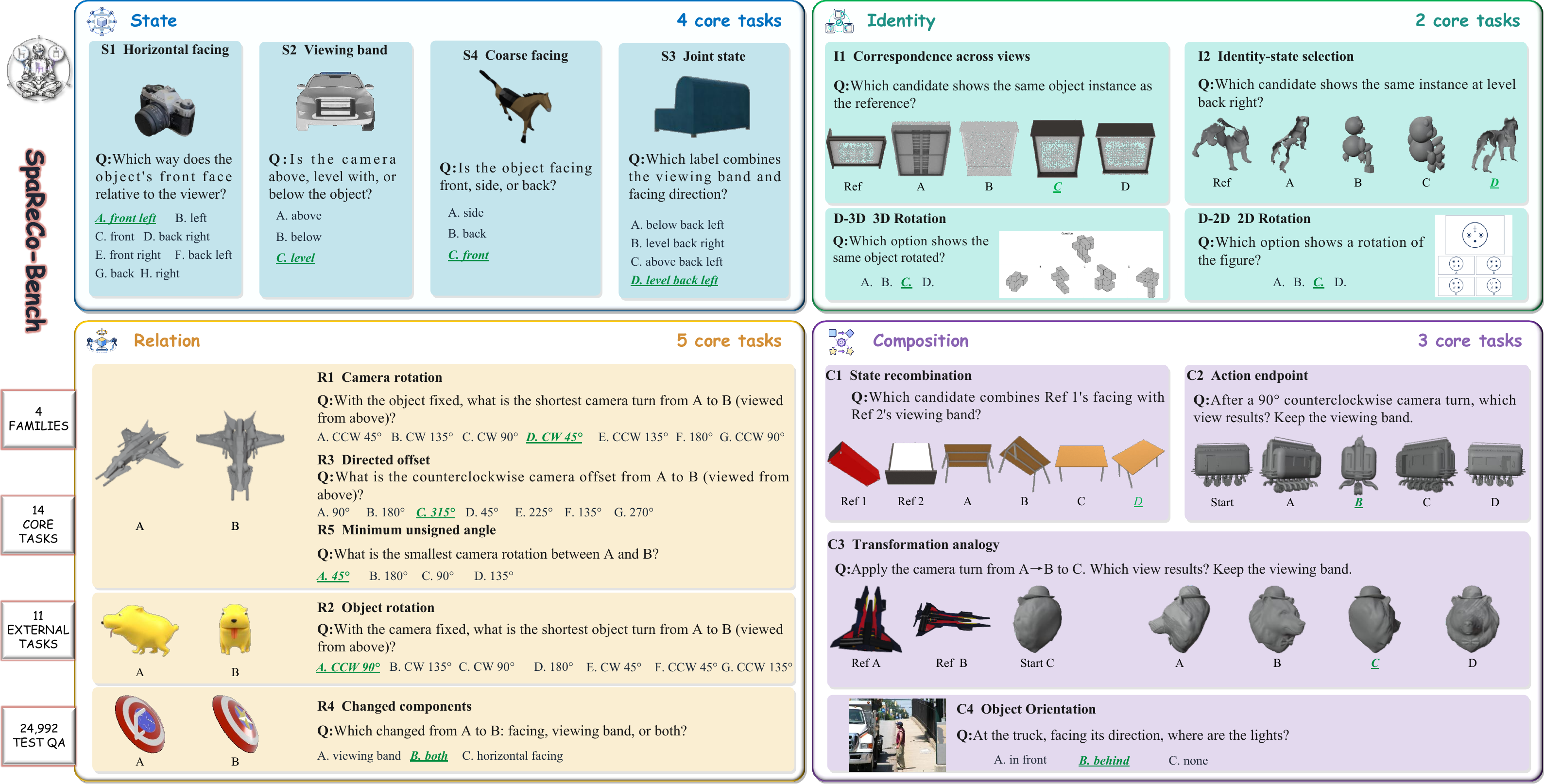}
  \caption{Overview of SpaReCo-Bench. The 14 core tasks span State, Identity,
  Relation, and Composition, illustrated alongside related external tasks.
  Composition includes state recombination, action application, and
  transformation analogy. Green underlined text marks correct answers.}
\label{fig:claim-overview}
\end{figure*}

Existing benchmarks advance compositional spatial evaluation through
hierarchical tasks and combinations of atomic abilities~\citep{zhang2025sphere,gong2026space10}.
Their coverage spans 3D properties and multi-object relations~\citep{ma2025threedsrbench},
perspective taking in SpinBench~\citep{zhang2026spinbench} and dynamic
transformations such as rotation and folding in Spatial-DISE~\citep{huang2026spatialdise},
and transformation-rule identification and transfer in KiVA~\citep{yiu2025kiva}.
Building on these advances, relating recognition to composition requires
three complementary forms of evidence. First, aggregate task accuracy
does not reveal whether attribute and compositional answers are jointly
correct on the same instance. This requires comparing attribute and
compositional answers elicited from the same visual input.
Second, a correct choice for one request leaves open whether the model
selects the newly requested state when the requirement changes. Controlled spatial-relation changes expose errors
concealed by performance on the original examples~\citep{kamath2023whats}.
Such tests must examine both the changed requirement and the constraints
that should remain satisfied. Third, final answers alone cannot distinguish
difficulties in acquiring spatial attributes from difficulties in using
them together. Structural interventions and staged diagnostics support
separate examination of perception and reasoning~\citep{li2026hallucination,jinseeing}.

\begin{table*}[!t]
\centering\normalfont\small
\begingroup
\definecolor{bcGreen}{HTML}{187546}
\definecolor{bcRed}{HTML}{AD3039}
\definecolor{bcAmber}{HTML}{976F1A}
\newcommand{\bcYes}{\textcolor{bcGreen}{\ding{51}}}
\newcommand{\bcNo}{\textcolor{bcRed}{\ding{55}}}
\newcommand{\bcPartial}{\textcolor{bcAmber}{$\triangle$}}
\caption{Spatial benchmark coverage. AR/AC: attribute recognition/composition. TR/TA: transformation recognition/analogy. \bcYes\ explicit, \bcPartial\ partial, \bcNo\ absent. QA denotes question--answer pairs.}
\label{tab:benchmark-comparison}
\setlength{\tabcolsep}{3pt}
\renewcommand{\arraystretch}{1.08}
\begin{tabular*}{\linewidth}{@{\extracolsep{\fill}}lccc cccc@{}}
\toprule
Benchmark & Size & Domain & Source & AR & AC & TR & TA\\
\midrule
BLINK~\citep{fu2024blink} & 3,807 QA & Mixed & Real + Synthetic & \bcYes & \bcNo & \bcYes & \bcYes\\
What's Up~\citep{kamath2023whats} & 820 images & Objects & Real & \bcYes & \bcNo & \bcNo & \bcNo\\
EgoOrientBench~\citep{jung2025egoorient} & 33,460 QA & Objects & Real + Synthetic & \bcYes & \bcNo & \bcNo & \bcNo\\
DORI~\citep{nichols2025dori} & 33,656 QA & Objects & Real + Synthetic & \bcYes & \bcPartial & \bcYes & \bcNo\\
RotBench-Large~\citep{niu2026rotbench} & 1,200 images & General & Real & \bcYes & \bcNo & \bcPartial & \bcNo\\
3DSRBench~\citep{ma2025threedsrbench} & 2,772 QA & General & Real + Synthetic & \bcYes & \bcPartial & \bcNo & \bcNo\\
SPHERE~\citep{zhang2025sphere} & 2,285 QA & General & Real & \bcYes & \bcYes & \bcNo & \bcNo\\
SpaCE-10~\citep{gong2026space10} & 5,122 QA & General & Real & \bcYes & \bcYes & \bcNo & \bcNo\\
VSI-Bench~\citep{yang2025vsibench} & 5,130 QA & General & Real & \bcYes & \bcPartial & \bcNo & \bcNo\\
MMSI-Bench~\citep{yang2026mmsibench} & 1,000 QA & General & Real & \bcYes & \bcYes & \bcYes & \bcNo\\
SpinBench~\citep{zhang2026spinbench} & 2,739 QA & Mixed & Real + Synthetic & \bcYes & \bcPartial & \bcYes & \bcNo\\
KiVA / KiVA-adults~\citep{yiu2025kiva} & 12,900 QA & Objects & Real & \bcPartial & \bcNo & \bcYes & \bcYes\\
OmniSpatial~\citep{jia2025omnispatialv1} & 1,533 QA & Mixed & Real + Synthetic & \bcYes & \bcPartial & \bcPartial & \bcPartial\\
Spatial-DISE Bench~\citep{huang2026spatialdise} & 559 QA & Cognition & Real + Synthetic & \bcYes & \bcPartial & \bcPartial & \bcNo\\
Spatial-DISE-12K test~\citep{huang2026spatialdise} & 1,854 QA & Cognition & Real + Synthetic & \bcYes & \bcPartial & \bcPartial & \bcNo\\
SpatialTree~\citep{xiao2026spatialtree} & 6,300 QA & Mixed & Real + Synthetic & \bcYes & \bcPartial & \bcYes & \bcNo\\
SpatiaLQA~\citep{xie2026spatialqa} & 9,605 QA & General & Real & \bcPartial & \bcYes & \bcNo & \bcNo\\
\midrule
\textbf{SpaReCo-Bench} & 24,992 QA & Mixed & Real + Synthetic & \bcYes & \bcYes & \bcYes & \bcYes\\
\bottomrule
\end{tabular*}
\endgroup
\end{table*}

The need to relate recognition and composition is apparent even among
correct answers to joint-state questions, as shown in
Fig.~\ref{fig:head-profile}. For EgoOrient-2B~\citep{jung2025egoorient},
only 7.03\% of views with a correct joint-state answer also receive
correct answers to both attribute questions. Even GPT-6
Astra~\citep{openai2026astra}, whose correct joint answers are almost
always accompanied by correct attribute judgments, achieves only
54.7\% Partial Group Accuracy (PGA) across all views. These observations
expose a gap between isolated successes and reliable coordination of
spatial judgments.

To examine this gap under controlled conditions, we introduce
\textbf{SpaReCo-Bench} (\textbf{Spa}tial \textbf{Re}cognition and \textbf{Co}mposition),
which links recognition and composition on the same instances. The linked tasks in
Fig.~\ref{fig:claim-overview} make this relationship directly observable
by pairing attribute and joint-state questions on shared object views.
Controlled changes within a fixed candidate gallery further reveal
whether models satisfy a new requirement while retaining the other
constraints. Matched instruction and demonstration tasks extend this
analysis to transferring the same transformation across objects.
The benchmark spans State, Identity, Relation, and Composition, with
14 tasks and 24,992 test questions. We report question accuracy and the
share of groups in which every answer is correct. Attribute assistance and
meaning-preserving rephrasing test how model choices respond to explicit
spatial information and to changes in wording. Comparing the same groups
across adaptation stages shows which groups become fully correct and which
lose previously correct answers.

Our evaluation of general-purpose VLMs, spatially tuned models, and
successive adaptation stages reveals a persistent recognition--composition
gap. Correct attribute answers can coexist with an incorrect joint answer,
and models can retain the correct object identity while repeating a view
that violates a changed state requirement. Supplying explicit attributes
reverses the relative performance of the base and language-adapted models
on state recombination. Adaptation improves overall performance and
corrects errors in some question groups, while substantial discrepancies remain.
These findings motivate assessing spatial learning through both
individual-task accuracy and satisfaction of all specified spatial constraints.

Our contributions are threefold:
\begin{itemize}
\item \textbf{A benchmark for spatial recognition and composition.} SpaReCo-Bench
evaluates both capabilities through shared views, fixed
candidate galleries, and paired transformations across 14 tasks.
\item \textbf{Evaluation of compositional constraint satisfaction.} We combine
question and group accuracy with controlled input conditions to examine
constraint satisfaction, responses to changed requirements, and action transfer.
\item \textbf{An empirical study of recognition and composition.}
Cross-model and adaptation comparisons characterize discrepancies between
individual-task performance and joint correctness across questions.
\end{itemize}

\section{Related Work}
\label{sec:related-work}
\paragraph{Spatial Tasks and Controls.}
Tab.~\ref{tab:benchmark-comparison} compares benchmark coverage. Spatial-DISE~\citep{huang2026spatialdise}
groups tasks along intrinsic/extrinsic and static/dynamic axes.
For composition, SPHERE~\citep{zhang2025sphere} progresses from basic skills to multi-skill integration, SpaCE-10~\citep{gong2026space10} builds tasks from atomic abilities, and MultihopSpatial~\citep{lee2026multihopspatial} requires both correct answers and target localization.
What'sUp~\citep{kamath2023whats} preserves object identity while varying spatial relations, SpinBench~\citep{zhang2026spinbench} controls reference frames and premises, and MMPerspective~\citep{tang2026mmperspective} tests perspective-preserving transformations.
SpinBench also tests egocentric bias and consistency under symmetric
and syntactic reformulations.
SpaReCo varies requests over a fixed gallery to test whether choices
satisfy changed and unchanged constraints.

\paragraph{Compositional Consistency.}
GQA-Sub~\citep{jing2022reasoningconsistency} pairs compositional questions
with sub-questions about their constituent objects, attributes, and relations.
AGQA-Decomp~\citep{gandhi2022compositionalconsistency} organizes video
questions into graphs that link each parent question to the simpler questions
it combines. Their evaluation reveals cases where a correct parent answer
coexists with incorrect answers to intermediate sub-questions.
ConBench~\citep{zhang2024conbench} examines the same knowledge point across
question formats with different answer spaces, testing whether answers remain
consistent as the response choices change.
SpaReCo examines spatial conjunctions and changing requirements,
tracking recognition and joint correctness on the same instances across adaptation stages.

\paragraph{Perception and Reasoning Errors.}
SPHERE~\citep{zhang2025sphere} probes component skills using factual assistance.
CRISP~\citep{li2026hallucination} intervenes with predicted or ground-truth
metric scene graphs. Seeing Without Understanding~\citep{jinseeing} separates
board perception from rule application. Kaesberg et al.~\citep{kaesberg2026visual}
reduce grounding errors through visual scaffolds. Supplying intermediate
descriptions tests how answers change when spatial facts are made explicit. Our attribute-assistance experiments supply
reference and candidate properties, while separate attribute and joint-state
questions assess answer consistency on the same input.

\paragraph{Spatial Supervision and Transfer.}
SpatialRGPT~\citep{cheng2024spatialrgpt} uses 3D scene information and depth inputs, and HiSpatial~\citep{liang2026hispatial} organizes supervision hierarchically.
EgoOrient~\citep{jung2025egoorient} aligns orientation annotations with the
user's viewpoint through egocentric instruction tuning.
Spatial-SSRL~\citep{liu2026spatial} derives verifiable rewards from image
transformations and depth relations, reducing reliance on annotated spatial answers.
SpatialTree~\citep{xiao2026spatialtree} examines transfer and interference
across skills. Its targeted fine-tuning experiments find interference among
low-level skills alongside transfer to higher-level abilities. Our SFT, CoT, and GRPO comparisons track attribute gains
and joint correctness on the same instances, alongside external transfer.

\section{SpaReCo-Bench}
\label{sec:benchmark}

SpaReCo-Bench links recognition and composition through shared inputs
across the 14 tasks in Fig.~\ref{fig:claim-overview}.

\subsection{Task Framework and Compositional Design}
\label{sec:spatial-variables}
\label{sec:linked-construction}\label{sec:matched-judgments}
The four families cover State (S1--S4), Identity (I1--I2), Relation
(R1--R5), and Composition (C1--C3). They separate state recognition, identity matching,
geometric relations, and decisions combining these requirements.
Eight viewer-relative facing
directions and three viewing bands (above, level, below) define 24 joint
states. Camera and object rotations hold the object and camera fixed,
respectively, with directions defined from above.

S1/S2/S3 query facing, viewing band, and joint state on the same
view, exposing joint errors despite correct component answers.
R1/R3/R5 describe offsets on matching view pairs.

I2 and C1 vary requirements over a fixed gallery. I2 requests different
states of the same identity. C1 combines facing from one reference with
viewing band from another: each attribute matches two candidates, whose
intersection identifies the annotated target. Four questions cover all
attribute combinations, associating errors with violated constraints.

C2/C3 share the target start view and candidate endpoints. C2 specifies
the transformation in text, while C3 demonstrates it on another object.
Both lead to the same endpoint, enabling paired evaluation of instructed
action application and transformation transfer. Definitions and examples
appear in \mbox{Appendix~\ref{supp:tasks}}.

\subsection{Data Construction}
\label{sec:data-quality}
We use OA-V1~\citep{wang2024orient},
Objaverse~\citep{deitke2023objaverse}, ABO~\citep{collins2022abo},
HouseCat6D~\citep{jung2024housecat6d}, CanoVerse~\citep{jin2026canoverse},
and Pix3D~\citep{sun2018pix3d}. OA-V1 supplies existing views and camera
annotations, while the other sources supply assets or aligned geometry for
controlled views. Orientation alignments and camera parameters determine
states. Task-specific criteria select views and candidates while preserving
source identities, image order, transformations, and question groups.

Programmatic checks cover image integrity, annotation correspondence,
candidate validity, answer mapping, and group completeness. Limited visual
screening retains unresolved symmetry, semantic-front, and motion-visibility
flags, documented in \mbox{Appendix~\ref{supp:quality-coverage}}.

Splits are disjoint by object identity, keeping each question group within
one split. The core test set contains
24,992 questions and 5,308 distinct images, including 4,694 S1/S2/S3
triples, 200 I2 pairs, 300 C1 quadruples, and 600 C2/C3 pairs.
\mbox{Appendix~\ref{supp:data}} gives detailed statistics and source processing.

\subsection{Evaluation Protocol}
\label{sec:diagnostic-protocol}\label{sec:group-metrics}
We report accuracy per task and an unweighted mean across 14 tasks.
Complete-group accuracy requires every answer in a group to be correct:
\begin{equation}
 \operatorname{Complete}(m)=
 \frac{1}{|\mathcal G|}\sum_{g\in\mathcal G}\prod_{q\in g}c_m(q).
\end{equation}
Here $c_m(q)\in\{0,1\}$ indicates model $m$'s correctness, and
$\mathcal G$ contains groups of the same construction. Scores are reported separately
for each group type. Correcting one answer raises task accuracy. It raises
complete-group accuracy only when every other answer in that group is already
correct. We align predictions by instance across models and adaptation stages
to distinguish a gain on one question from a gain that completes a group. State selection,
attribute assistance, and rephrasing are analyzed
in Sec.~\ref{sec:same-view-joint}.

\section{Spatial Reasoning Adaptation}
\label{sec:method}

\subsection{Spatial Chain-of-Thought Supervision}
\label{sec:cot-supervision}
Starting from \sparecoSFT{}, task-specific programs derive explanations
from spatial annotations: they identify attributes, apply constraints
or transformations, and reject distractors. C1 combines reference
attributes, while C3 transfers the demonstrated displacement to a new start
state. Inputs remain images, questions, and options.
For input $x$ and target $y$ containing the explanation, answer, and EOS, we minimize
\begin{equation}
 \mathcal L_{\mathrm{CoT}}
 =-\mathbb E_{(x,y)\sim\mathcal D}
 \left[\frac{1}{|y|}\sum_{t=1}^{|y|}
 \log\pi_\theta(y_t\mid x,y_{<t})\right].
 \label{eq:cot-supervision}
\end{equation}
The loss averages target-token cross-entropy per example, masking input
and padding positions. \mbox{Appendix~\ref{supp:training-scope-protocol}}
specifies the parameters updated at each stage.

\subsection{GRPO with Verifiable Rewards}
\label{sec:linked-grpo}
We continue from \sparecoCoT{} with GRPO~\citep{shao2024deepseekmath},
preserving question groups within batches. For each question, we sample
$K$ responses independently. Each benchmark group $U_i$ contains different
questions about the same instance. For sample $y_{ik}$, $a_{ik}\in\{0,1\}$ indicates
answer correctness and $c_{ik}$ is the fraction of attributes matching the
gold option among those that vary across candidates:
\begin{equation}
 r_{ik}=a_{ik}+\alpha c_{ik}.
 \label{eq:question-reward}
\end{equation}
This assigns partial credit to options satisfying some constraints.
For questions $\mathcal N(i)$ sharing an annotated attribute or
transformation relation with $i$, let $\phi_{ij}$ score its satisfaction:
\begin{equation}
 R_{ik}=\frac{1}{K|\mathcal N(i)|}
 \sum_{j\in\mathcal N(i)}\sum_{\ell=1}^{K}
 \phi_{ij}(y_{ik},y_{j\ell}).
 \label{eq:relation-reward}
\end{equation}
For C1, answers must satisfy the changed attribute and agree on the
unchanged attribute. For state questions, the shared attribute must agree
with the annotation.

We weight answer correctness by the other questions'
empirical accuracy, $\bar a_j=K^{-1}\sum_{\ell=1}^{K}a_{j\ell}$:
\begin{equation}
 G_{ik}=a_{ik}\prod_{j\in U_i\setminus\{i\}}\bar a_j.
 \label{eq:group-completion-credit}
\end{equation}
Here $U_i$ is the corresponding question group. The relation reward checks
spatial constraints, while $G_{ik}$ estimates complete-group success.
We use
\begin{equation}
 \begin{aligned}
 A_{ik}={}&\frac{r_{ik}-\bar r_i}{s_i(r)+\varepsilon}\\
 &+\lambda_i(R_{ik}-\bar R_i)+\gamma(G_{ik}-\bar G_i),
 \end{aligned}
 \label{eq:linked-advantage}
\end{equation}
in the clipped GRPO objective. Means and sample standard deviations are
computed across the $K$ samples for each question. Relation and group terms
are centered separately and zero when absent. For C2/C3, endpoint agreement
duplicates pair correctness, so $\lambda_i=0$.
\mbox{Appendix~\ref{supp:linked-reward-design}} specifies the reward
coefficients and optimization settings.

\begin{figure}[t]
\centering
\includegraphics[width=\columnwidth,trim=43bp 38bp 28bp 24bp,clip]{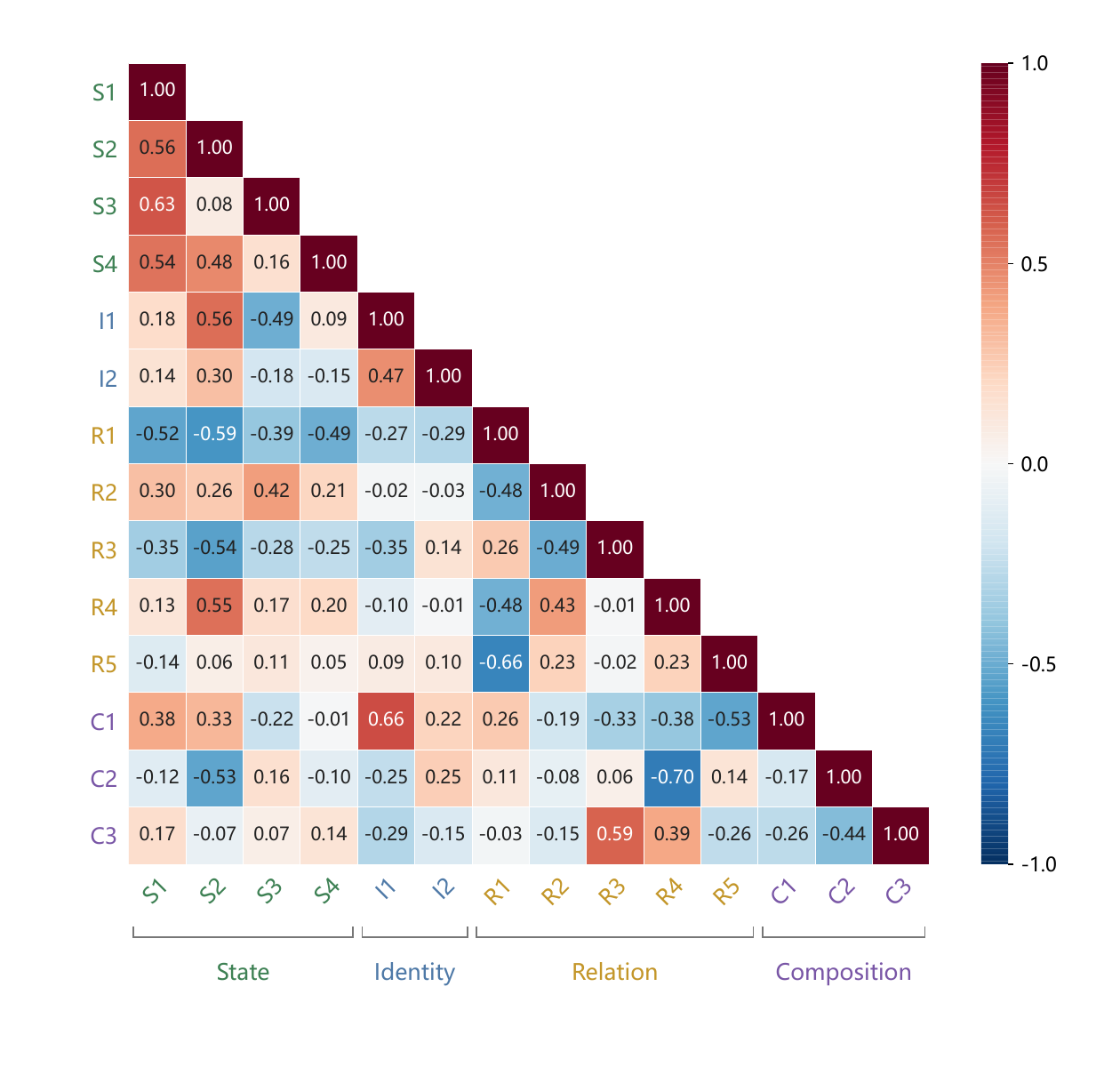}
\caption{Cross-model correlations between task accuracies. Each cell shows
Pearson's $r$ across 11 models.}
\label{fig:task-score-correlations}
\end{figure}

\begin{figure*}[!t]
\centering
\includegraphics[width=\textwidth]{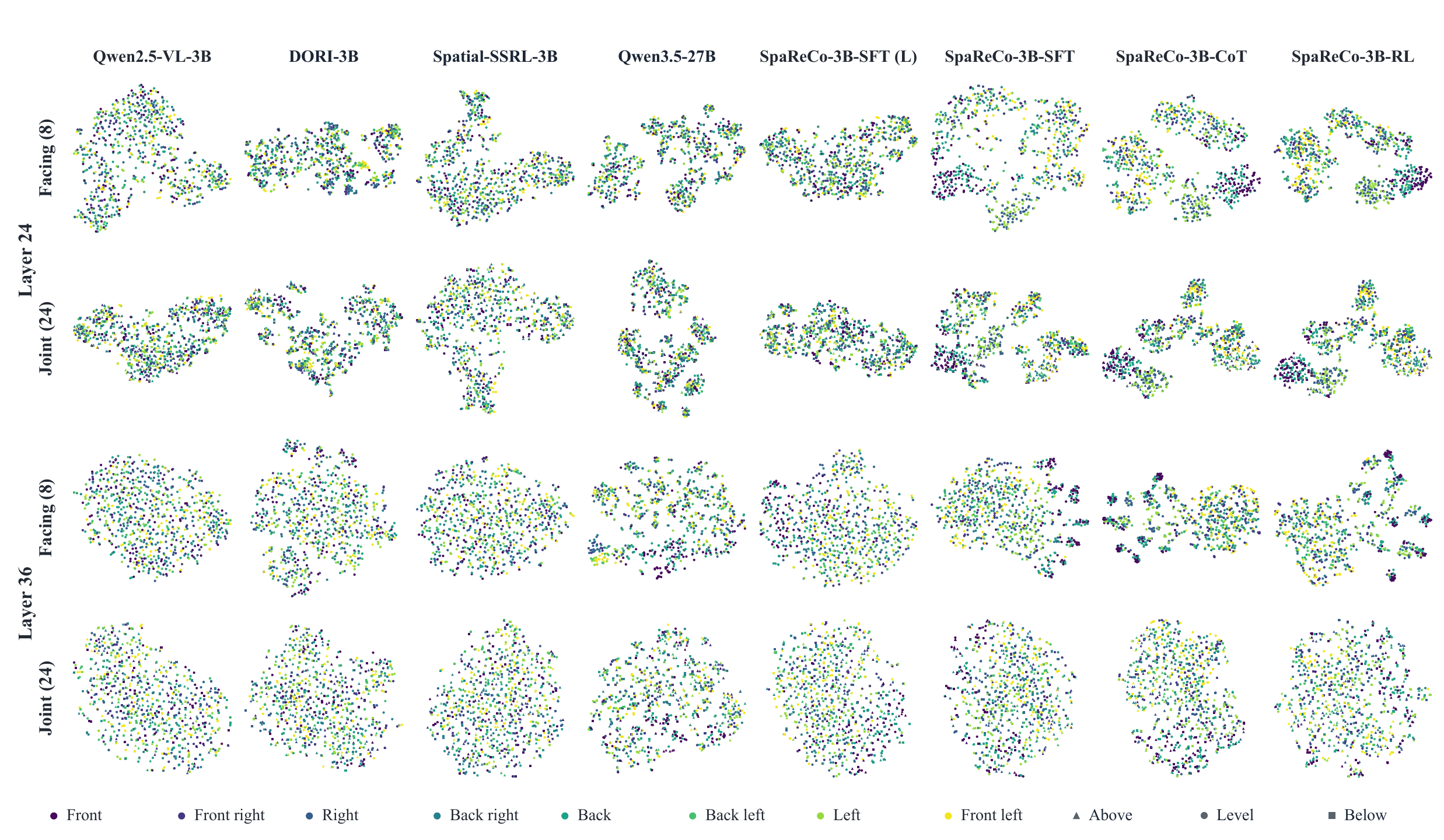}
\caption{Feature projections for S1 and S3 at layers 24 (upper block) and 36
(lower block). Colors indicate facing; S3 marker shapes indicate viewing band.}
\label{fig:main-state-probes}
\end{figure*}

\begin{figure}[!htbp]
\centering
\includegraphics[width=\columnwidth]{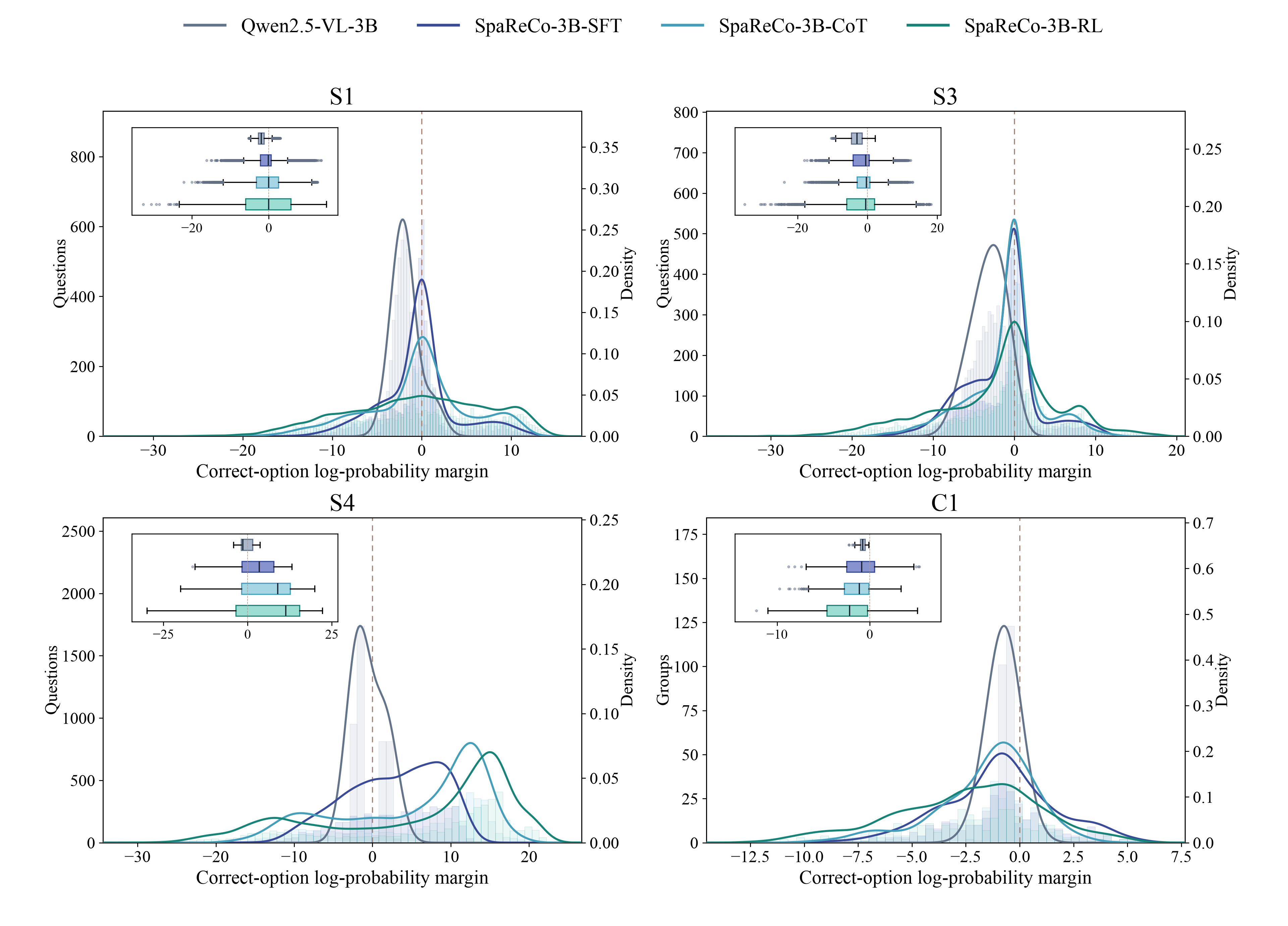}
\caption{Correct-option margins across training stages. S1, S3, and S4 use
complete-option scores; C1 uses the minimum candidate-token margin within each
four-question group. Larger margins indicate stronger preference for the correct option.}
\label{fig:state-c1-margin}
\end{figure}

\section{Experiments}
\label{sec:experiments}\label{sec:benchmark-evaluation}

\subsection{Models and Metrics}
\label{sec:experimental-setup}\label{sec:training-conditions}
\label{sec:benchmark-performance}
We evaluate general-purpose and spatially tuned VLMs alongside SpaReCo
on the 14 tasks. SpaReCo adapts Qwen2.5-VL-3B~\citep{bai2025qwen25vl}
on the benchmark's training data. We use the metrics in
Sec.~\ref{sec:group-metrics}. \mbox{Appendix~\ref{supp:models-inference}}
specifies decoding and scoring.

\subsection{Overall Performance}
\begin{table*}[t]
\centering\normalfont\small
\caption{Spatial accuracy (\%) of general-purpose and spatially tuned VLMs.
EgoOrient~\citep{jung2025egoorient} uses our InternVL3-2B~\citep{zhu2025internvl3}
reproduction. Best and second-best scores are bold and underlined, respectively.}
\label{tab:model-profile}
\setlength{\tabcolsep}{1.4pt}
\renewcommand{\arraystretch}{1.12}

\begin{tabularx}{\linewidth}{@{}l*{4}{>{\hsize=.99\hsize\linewidth=\hsize\raggedleft\arraybackslash}X}>{\hsize=1.13\hsize\linewidth=\hsize\raggedleft\arraybackslash}X*{9}{>{\hsize=.99\hsize\linewidth=\hsize\raggedleft\arraybackslash}X}@{}}
\toprule
\multicolumn{1}{c}{\multirow{2}{*}{Model}} & \multicolumn{4}{c}{\textbf{State}} & \multicolumn{2}{c}{\textbf{Identity}} & \multicolumn{5}{c}{\textbf{Relation}} & \multicolumn{3}{c}{\textbf{Composition}}\\
\cmidrule(lr){2-5}\cmidrule(lr){6-7}\cmidrule(lr){8-12}\cmidrule(lr){13-15}
 & \makebox[\linewidth][c]{S1} & \makebox[\linewidth][c]{S2} & \makebox[\linewidth][c]{S3} & \makebox[\linewidth][c]{S4} & \makebox[\linewidth][c]{I1} & \makebox[\linewidth][c]{I2} & \makebox[\linewidth][c]{R1} & \makebox[\linewidth][c]{R2} & \makebox[\linewidth][c]{R3} & \makebox[\linewidth][c]{R4} & \makebox[\linewidth][c]{R5} & \makebox[\linewidth][c]{C1} & \makebox[\linewidth][c]{C2} & \makebox[\linewidth][c]{C3}\\
\midrule
\multicolumn{15}{@{}l}{\emph{General-purpose VLMs}}\\
Qwen2.5-VL-3B~\citep{bai2025qwen25vl} & 15.89 & 42.54 & 5.24 & 37.64 & 32.25 & 25.75 & 14.08 & 14.50 & 12.45 & 34.75 & 27.80 & 25.25 & 24.83 & 24.50\\
Qwen3.5-27B~\citep{qwen3.5} & 35.30 & 57.44 & 14.70 & 45.85 & 36.25 & 26.00 & 16.34 & 19.25 & 18.41 & 38.50 & 29.24 & 25.25 & 25.50 & 26.00\\
InternVL3-2B~\citep{zhu2025internvl3} & 15.15 & 30.25 & 5.13 & 36.71 & 28.00 & 25.50 & 14.44 & 14.50 & 15.88 & 32.00 & 29.42 & 25.25 & 26.50 & 24.67\\
LLaVA-OneVision-7B~\citep{li2024llavaonevision} & 23.69 & 44.61 & 7.50 & 41.39 & 24.25 & 28.50 & 13.54 & 14.75 & 14.08 & 36.00 & 27.98 & 25.25 & 26.00 & 25.50\\
DeepSeek-VL2-Tiny~\citep{wu2024deepseekvl2} & 13.23 & 30.36 & 4.15 & 35.94 & 22.00 & 26.75 & 15.61 & 13.00 & 17.15 & 33.50 & 25.45 & 25.00 & 25.67 & 27.50\\
GLM-Edge-V-5B~\citep{thudm2024glmedge} & 17.11 & 38.73 & 5.09 & 41.54 & 24.75 & 17.00 & 14.80 & 14.75 & 13.54 & 35.75 & 26.90 & 25.25 & 23.00 & 26.33\\
GPT-6 Astra ~\citep{openai2026astra} & \textbf{63.29} & 80.55 & \textbf{55.41} & \textbf{72.71} & \textbf{100.00} & \textbf{92.25} & \textbf{80.42} & \textbf{74.25} & \textbf{80.14} & \textbf{97.50} & \textbf{87.36} & \textbf{84.17} & \textbf{81.83} & \textbf{79.17}\\
\midrule
\multicolumn{15}{@{}l}{\emph{Spatially tuned VLMs}}\\
DORI-3B~\citep{nichols2025dori} & 23.46 & 40.20 & 7.93 & 37.24 & 29.75 & 24.25 & 13.81 & 16.75 & 12.64 & 35.50 & 27.44 & 25.67 & 24.17 & 26.33\\
EgoOrient-2B~\citep{jung2025egoorient} & 14.74 & 29.95 & 6.67 & 36.94 & 20.50 & 21.75 & 15.07 & 14.00 & 12.82 & 30.00 & 28.52 & 24.92 & 28.50 & 23.67\\
VST-SFT-3B~\citep{yang2025vst} & 15.53 & 33.34 & 7.52 & 35.39 & 11.25 & 20.25 & 14.71 & 13.25 & 15.88 & 36.75 & 28.52 & 24.25 & 24.00 & 26.83\\
VST-RL-3B~\citep{yang2025vst} & 15.79 & 33.08 & 7.33 & 39.71 & 12.75 & 22.50 & 13.27 & 16.75 & 14.98 & 37.25 & 30.51 & 23.00 & 26.33 & 26.67\\
SpatialLadder-3B~\citep{li2025spatialladder} & 12.12 & 40.88 & 4.67 & 35.96 & 30.50 & 26.50 & 14.17 & 15.75 & 13.72 & 38.25 & 30.14 & 24.67 & 24.00 & 24.50\\
Spatial-SSRL-3B~\citep{liu2026spatial} & 18.00 & 40.37 & 5.09 & 39.35 & 36.00 & 25.75 & 13.27 & 13.00 & 15.16 & 34.75 & 30.69 & 24.83 & 24.67 & 26.67\\
Spatial-DISE-tuned 7B~\citep{huang2026spatialdise} & 25.24 & 34.24 & 8.63 & 40.73 & 20.75 & 18.00 & 13.99 & 15.50 & 15.34 & 43.50 & 29.78 & 25.58 & 25.67 & 25.50\\
\midrule
\rowcolor{TableBand}
\sparecoSFT{} & 45.01 & 86.05 & 36.83 & 66.89 & \underline{92.50} & 83.50 & 34.48 & \underline{35.50} & 33.94 & 73.00 & \underline{63.18} & 68.42 & \underline{54.17} & \underline{43.17}\\
\rowcolor{TableBand}
\sparecoCoT{} & 52.28 & \textbf{88.56} & 42.52 & 71.41 & \underline{92.50} & \underline{83.75} & \underline{35.02} & 35.25 & \underline{35.20} & 72.00 & 59.93 & 70.08 & 53.00 & 40.50\\
\rowcolor{TableBand}
\sparecoRL{} & \underline{53.07} & \underline{88.50} & \underline{43.67} & \underline{71.54} & 91.75 & 83.25 & 34.39 & 34.50 & 34.30 & \underline{76.50} & 60.65 & \underline{71.33} & \underline{54.17} & 41.67\\
\bottomrule
\end{tabularx}
\end{table*}

Recognition strength does not consistently predict composition, as shown
in Tab.~\ref{tab:model-profile}.
Qwen3.5-27B~\citep{qwen3.5} exceeds Qwen2.5-VL-3B~\citep{bai2025qwen25vl}
on facing and viewing-band recognition, yet both score 25.25\% on C1.
External spatially tuned baselines score 23.00--25.67\%, close to
four-choice chance.

SpaReCo reaches 68.42--71.33\% on C1, compared with 84.17\% for
GPT-6 Astra~\citep{openai2026astra}. However, C3 trails C2 by
11.00--12.50 percentage points across SpaReCo stages. Despite shared
target states and candidates, transferring a demonstrated transformation
remains less accurate than applying an explicit instruction. The conditions
differ in both how the transformation is specified and the additional
demonstration views, while keeping the target endpoint fixed.

The correlations in Fig.~\ref{fig:task-score-correlations} average
0.41 within State tasks and 0.02 between State and Composition across 11 baselines.
This weak association motivates the following instance-level comparisons.

\subsection{Error Analysis}
\label{sec:spatial-learning}\label{sec:training-transfer}
\label{sec:same-view-joint}\label{sec:condition-reliability}
\label{sec:fact-diagnosis}\label{sec:compositional-diagnosis}
\label{sec:recognition-sufficiency}\label{sec:information-controls}
\label{sec:equivalent-inputs}
Joint-state and attribute answers can be inconsistent, as illustrated in
Fig.~\ref{fig:head-profile}. Among views where
EgoOrient-2B~\citep{jung2025egoorient} answers S3 correctly, only 7.03\%
also receive correct S1/S2 answers.
Conversely, newly correct attribute answers after adaptation can accompany
incorrect joint answers, as detailed in \mbox{Appendix~\ref{supp:same-view-transitions}}.
Task averages obscure these within-instance discrepancies.

On I2, the language-only \sparecoSFTL{} control selects the correct identity on about
89\% of questions, but satisfies both state requests in only 29.50\% of
pairs. Repeated selections under changed requests expose failure to adjust
the state within a fixed gallery, beyond identity recognition.

C1 attribute assistance reverses model ordering. On original images,
\sparecoSFTL{} exceeds Qwen2.5-VL-3B~\citep{bai2025qwen25vl} (35.08\% versus 27.33\%), while with annotated
attributes, Qwen2.5-VL-3B leads at 86.50\% versus 60.17\%.
Images, candidate order, and the conjunction remain fixed.
Thus, performance from images alone does not predict performance when
attributes are explicitly supplied.

Rephrasing C1 lowers the specialized control from 49.17\% to 41.33\%
with unchanged images, candidates, and requirements. The correct option
stays fixed under rephrasing, while the two I2 requests have different
correct options in the same gallery. A model that answers both requests
correctly must preserve its choice under rephrasing and change it when the
requested state changes. These controls test stability under equivalent
wording and responsiveness to a new constraint. Intervention protocols appear in
\mbox{Appendix~\ref{supp:input-intervention-protocol}}.

\begin{table*}[!t]
\centering\normalfont\small
\caption{External evaluation scores (\%). Best and second-best scores in each column are bold and underlined, respectively.}
\label{tab:external-transfer-main}
\setlength{\tabcolsep}{1.3pt}
\renewcommand{\arraystretch}{1.15}
\resizebox{\linewidth}{!}{%
\begin{tabular}{@{}l*{17}{c}@{}}
\toprule
\textbf{Model}
 & \textbf{\footnotesize Spin.}
 & \multicolumn{2}{c}{\textbf{\footnotesize SpatialTree}}
 & \multicolumn{2}{c}{\textbf{\footnotesize Spatial-DISE}}
 & \textbf{\footnotesize RoboSpatial}
 & \textbf{\footnotesize EgoOrient}
 & \textbf{SAT}
 & \textbf{\footnotesize 3DSR.}
 & \textbf{\footnotesize OmniSpatial}
 & \textbf{\footnotesize CoSpace}
 & \multicolumn{3}{c}{\textbf{KiVA}}
 & \multicolumn{3}{c}{\textbf{KiVA-adults}}\\
\cmidrule(lr){3-4}\cmidrule(lr){5-6}\cmidrule(lr){12-12}
\cmidrule(lr){13-15}\cmidrule(lr){16-18}
 & & ST-S & C4 & D-3D & D-2D & \footnotesize Config. & Verify & & \footnotesize Circular &
 & CS-A & \makebox[21pt]{K-T} & \makebox[21pt]{K-M} & \makebox[21pt]{K-A}
 & KA-T & KA-M & KA-A\\
\midrule
Qwen2.5-VL-3B~\citep{bai2025qwen25vl} & 49.40 & 30.77 & 43.70 & 27.42 & 21.74 & 78.86 & 61.33 & 56.67 & 43.20 & 41.29 & 50.00 & 81.33 & \underline{48.67} & 30.00 & 82.29 & 39.43 & 27.71\\
HiSpatial-3B~\citep{liang2026hispatial} & 49.11 & \textbf{52.31} & \textbf{65.19} & 25.53 & 30.43 & \textbf{91.87} & \textbf{79.76} & 51.00 & 5.90 & 28.51 & 50.00 & 2.00 & 2.00 & 15.33 & 0.29 & 2.00 & 12.00\\
EgoOrient-2B~\citep{jung2025egoorient} & 49.80 & 40.00 & 42.22 & \underline{27.90} & 26.09 & 77.24 & 64.97 & 49.00 & \textbf{45.80} & 40.51 & \underline{52.00} & 83.33 & 47.33 & \textbf{37.33} & 80.00 & \textbf{45.71} & \textbf{34.57}\\
Spatial-SSRL-3B~\citep{liu2026spatial} & 53.60 & 36.92 & \underline{51.11} & 21.99 & \textbf{43.48} & \underline{86.18} & 62.36 & 65.00 & 44.70 & 40.77 & \textbf{53.33} & 89.33 & 48.00 & 24.67 & 89.43 & \underline{41.43} & 26.00\\
SAT-Qwen2.5-VL~\citep{ray2025sat} & 52.06 & \underline{43.08} & 50.37 & \textbf{28.84} & \underline{34.78} & 71.54 & 64.93 & \textbf{75.33} & 28.00 & \textbf{43.44} & 50.00 & \textbf{98.67} & \textbf{54.00} & 14.00 & \textbf{99.71} & 37.43 & 8.86\\
SpaceOm~\citep{remyx2025spaceom} & 49.54 & 33.85 & 45.93 & 25.53 & 30.43 & 80.49 & 60.34 & 61.00 & 44.70 & \underline{42.01} & 50.00 & 84.00 & 45.33 & 30.67 & 82.86 & 36.57 & 27.14\\
\midrule
\rowcolor{TableBand}
\sparecoSFT{} & \underline{54.44} & 33.85 & 45.93 & 26.24 & 21.74 & 80.49 & \underline{66.75} & 61.33 & \underline{45.30} & 40.77 & 50.00 & \underline{96.67} & 34.67 & 24.00 & 93.14 & 16.29 & 26.00\\
\rowcolor{TableBand}
\sparecoCoT{} & 54.14 & 32.31 & 47.41 & 24.11 & 26.09 & 81.30 & 62.47 & 65.67 & 44.60 & 40.05 & 50.00 & 95.33 & 32.67 & \underline{31.33} & \underline{94.29} & 20.00 & \underline{32.00}\\
\rowcolor{TableBand}
\sparecoRL{} & \textbf{54.87} & 32.31 & 49.63 & 25.77 & 21.74 & 80.49 & 63.22 & \underline{66.67} & 44.70 & 40.05 & 50.00 & 94.00 & 35.33 & 26.00 & 93.71 & 21.43 & 24.00\\
\bottomrule
\end{tabular}}
\end{table*}

\subsection{Post-Training Results}
\label{sec:posttraining}\label{sec:interventions}
\label{sec:visual-update}\label{sec:training-scope-results}
\label{sec:full-data-training}
At 3,500 updates, the language-only \sparecoSFTL{} control and the visual
SFT checkpoint both achieve about 89\% identity accuracy on I2. Updating the visual modules raises complete-pair accuracy from
29.50\% to 58.00\% and more than halves repeated selections. The gain comes
from selecting the requested state more reliably.

Task-mean accuracy rises from 58.33\% for \sparecoSFT{} to 59.43\% for
\sparecoCoT{} and 59.95\% for \sparecoRL{}, but changes differ by task.
\sparecoCoT{} improves facing and
joint-state accuracy, with S1 rising from 45.01\% to 52.28\%.
C2/C3 do not improve, and C3 falls from 43.17\% to 40.50\%.
Better state judgments therefore do not imply better action transfer.

GRPO adds a net 150 fully correct S1/S2/S3 groups and five C1 groups.
\mbox{Appendix~\ref{supp:posttraining-groups}} reports task and group accuracy.
Complete-group accuracy rises from 33.75\% to 36.94\% and from 42.33\%
to 44.00\%, respectively. I2 remains at 73.00\%, while C2/C3 rises from
27.00\% to 28.33\%, leaving most action pairs with at least one incorrect
endpoint. R1--R3 accuracies decline, so group-level gains
do not extend uniformly to geometric relations.
Fig.~\ref{fig:main-state-probes} shows facing and joint-state feature
projections at two depths. The paired plots use the same views, allowing
facing and joint-state prompts to be compared with object and state
coverage held fixed. Fig.~\ref{fig:state-c1-margin} compares
correct-option margins across checkpoints. For C1, each value is the lowest
margin across four questions sharing a candidate gallery. Positive values
require the correct option to lead on all four questions. Negative values
identify groups containing at least one question on which a competing option
scores higher, even if the remaining questions have large positive margins.

\begin{figure}[!t]
\centering
\includegraphics[width=\columnwidth]{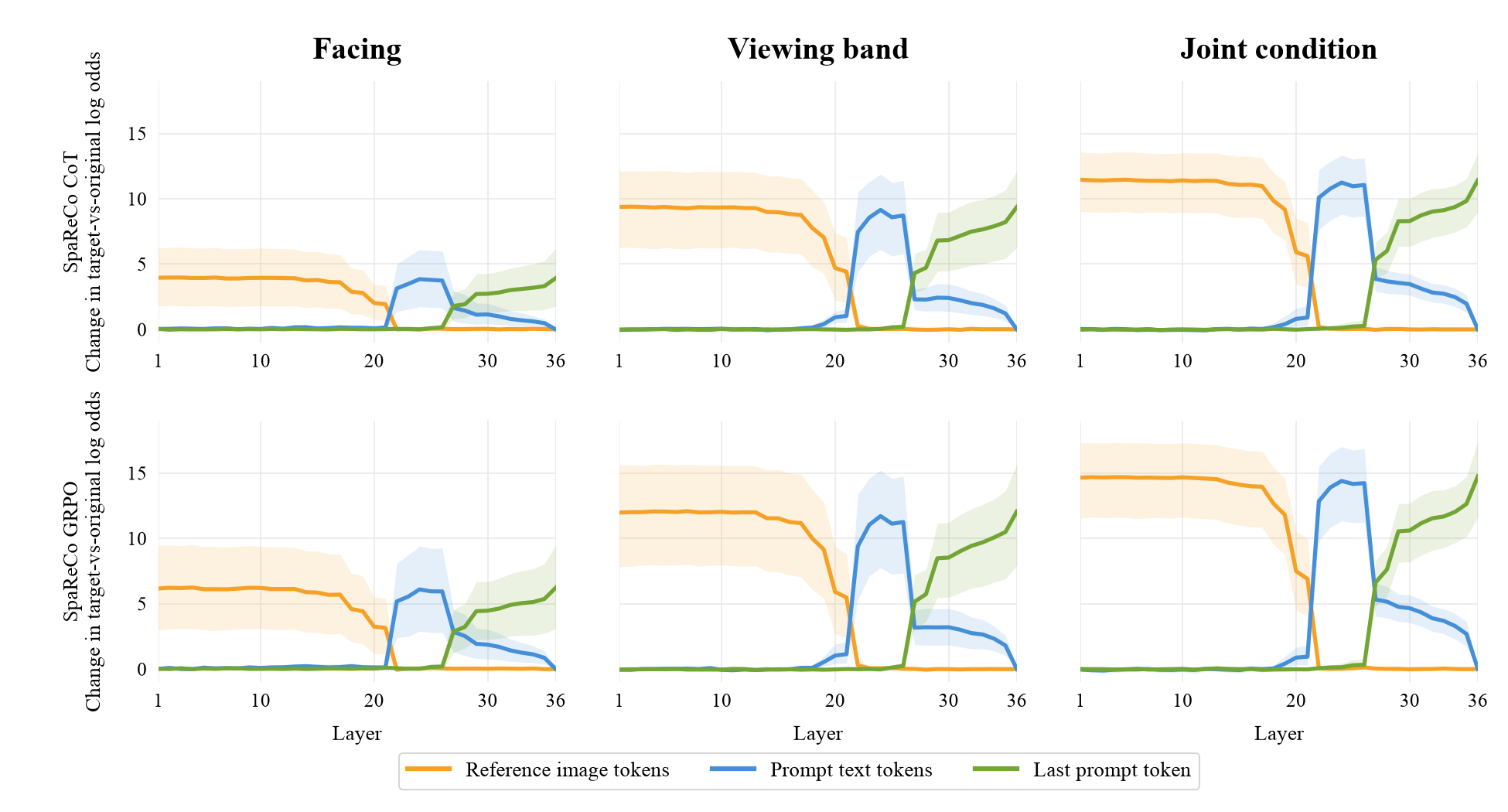}
\caption{Layer-wise activation-patching effects on C1.}
\label{fig:c1-layer-interventions}
\end{figure}

\subsection{Layer-wise Activation Interventions}
\label{sec:c1-layer-interventions}
The projections in Fig.~\ref{fig:main-state-probes} show how features are
organized on state questions. We test how replacing internal activations
changes candidate scores on C1, using the same 12 groups for
\sparecoCoT{} and \sparecoRL{}. Following the activation-patching
approach of \citet{salazar2026pathways}, we independently replace
reference-image, prompt-text, or last-prompt-token states at each of the
36 decoder layers using matched counterfactual conditions.
Joint image interventions combine the two single-attribute donors;
joint text and last-token interventions use the joint-condition donor.
We measure the change in target-versus-original candidate log odds
under a fixed answer prefix. Shading indicates 95\% percentile-bootstrap
intervals over the 12 groups, which may share objects.

Fig.~\ref{fig:c1-layer-interventions} shows similar layer-dependent
profiles in both models. Image-token effects are largest in earlier
layers, text-token effects peak around layers 22-26, and last-token
effects emerge later. \sparecoRL{} exhibits larger unnormalized shifts
in candidate log odds while retaining a similar profile. These observations identify
representation sites that influence constrained compositional scoring
in this pilot.

\subsection{External Evaluation}
\label{sec:external-transfer}
\begin{figure}[!t]
\centering
\includegraphics[width=\columnwidth]{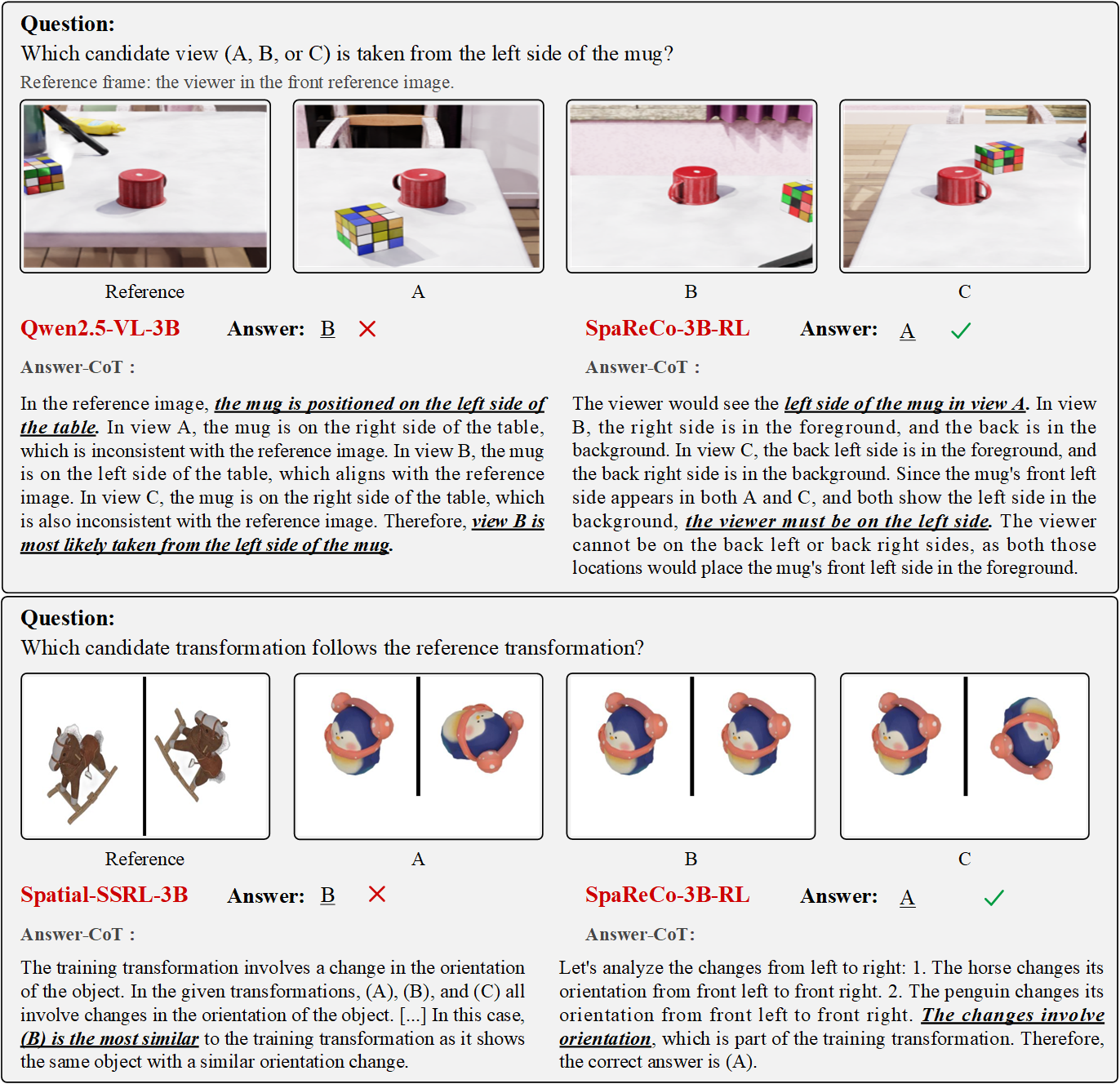}
\caption{Example results on SpinBench~\citep{zhang2026spinbench} and KiVA~\citep{yiu2025kiva}.}
\label{fig:spinbench-case}
\end{figure}

The external results in Tab.~\ref{tab:external-transfer-main} show task-dependent transfer.
Fig.~\ref{fig:spinbench-case} shows example model outputs on
SpinBench~\citep{zhang2026spinbench} and KiVA~\citep{yiu2025kiva}.
The SpinBench example uses a separate shared explanation prompt. The KiVA
example uses single-stage visual analogy scoring.
\sparecoRL{} outperforms Qwen2.5-VL-3B~\citep{bai2025qwen25vl} on SpinBench and
reference-relative orientation in SpatialTree~\citep{xiao2026spatialtree},
and gains 10.00 percentage points on SAT~\citep{ray2025sat}.
OmniSpatial~\citep{jia2025omnispatialv1} instead declines from 41.29\%
to 40.05\%.

Within KiVA's selected 2D Rotation trials, Verbal
Classification rises from 81.33\% to 94.00\%, while rotation-angle
specification falls from 48.67\% to 35.33\%.
Visual Extrapolation does not improve, and KiVA-adults shows the same pattern.
Category recognition, parameter specification, and endpoint prediction
thus exhibit different transfer effects.

The transition from \sparecoSFT{} to \sparecoRL{} also has different
effects across benchmarks: accuracy rises from 61.33\% to 66.67\% on SAT
but falls from 40.77\% to 40.05\% on
OmniSpatial. Benchmark-specific comparisons and protocols appear in
\mbox{Appendix~\ref{supp:external-zero-shot}}.

\section{Limitations}
\label{sec:limitations}
SpaReCo-Bench focuses on object views, spatial states, and their
composition, evaluating spatial judgments primarily through image-based
questions. Its coverage is bounded by the selected objects, viewpoints,
and spatial transformations, with limited assessment of continuous motion
and real-world interaction. Our analysis compares the correctness of attribute
and compositional answers on the same instances.
Our activation analysis covers 12 C1 groups under constrained candidate
scoring; the mechanisms underlying free-form reasoning remain unresolved.

\section{Conclusion}
\label{sec:conclusion}\label{sec:discussion}
We introduced SpaReCo-Bench, a benchmark that connects spatial attribute
recognition, joint judgments, and changing requirements through shared
visual instances. Our experiments show that correct judgments of individual
attributes do not always lead to a correct joint answer. Models can also
identify the target object yet fail to adjust their selection when its
required state changes. Comparing linked answers reveals whether recognition gains extend
to satisfying multiple spatial constraints.

\label{sec:main-end}

{\small
\interlinepenalty=10000
\bibliographystyle{ieeenat_fullname}
\bibliography{references}

}
\clearpage
\begingroup

\definecolor{accent}{HTML}{245D70}
\definecolor{papergray}{HTML}{F4F6F7}
\newcolumntype{P}[1]{>{\raggedright\arraybackslash}p{#1}}
\setlength{\tabcolsep}{4pt}\renewcommand{\arraystretch}{1.16}
\newcommand{\baseQwen}{Base Qwen}
\newcommand{\sThreeQwen}{Joint state SFT}
\newcommand{\cOneQwen}{State recombination SFT}
\newcommand{\sourcecard}[3]{%
\fcolorbox{accent}{white}{\begin{minipage}[t]{0.425\linewidth}\centering
\includegraphics[width=\linewidth,height=25mm,keepaspectratio]{#1}\par
\vspace{1.5pt}{\small\rmfamily\bfseries #2}\par
{\footnotesize\sffamily #3}\end{minipage}}}
\setcounter{secnumdepth}{3}
\newcommand{\taskstart}[1]{\subsubsection{#1}}

\newcommand{\taskfamilyexample}[3]{%
  \begin{figure*}[p]
  \centering
  \includegraphics[page=#1,pagebox=cropbox,width=\textwidth,height=.93\textheight,keepaspectratio]{previews/appendix_task_examples/appendix_task_examples.pdf}
  \caption{#2}#3
  \end{figure*}}

\newcommand{\taskexample}[3]{%
  \begin{figure}[!htbp]
  \centering
  \includegraphics[page=#1,width=\columnwidth]{previews/appendix_task_examples/appendix_task_examples.pdf}
  \caption{#2}#3
  \end{figure}}
\appendix
\setcounter{figure}{0}
\setcounter{table}{0}
\renewcommand{\thefigure}{S\arabic{figure}}
\renewcommand{\thetable}{S\arabic{table}}
\renewcommand{\theHfigure}{supp.figure.\arabic{figure}}
\renewcommand{\theHtable}{supp.table.\arabic{table}}
\raggedbottom
\twocolumn[{\begin{minipage}{\textwidth}
\centering\Large\textbf{\thetitle}\\[4pt]
\large Supplementary Material\\[8pt]
\vspace{10pt}
\raggedright\normalsize\textbf{Contents}\par\vspace{5pt}
\begin{minipage}[t]{.485\linewidth}\small
\begin{tabular*}{\linewidth}{@{}p{.82\linewidth}@{\extracolsep{\fill}}r@{}}
\hyperref[supp:data]{\textbf{\ref{supp:data} Benchmark Construction}} & \pageref{supp:data}\\[2pt]
\hyperref[supp:reference]{\hspace{.7em}Sources and task coverage} & \pageref{supp:reference}\\[2pt]
\hyperref[supp:annotation-construction]{\hspace{.7em}Annotations and view eligibility} & \pageref{supp:annotation-construction}\\[2pt]
\hyperref[supp:splits-statistics]{\hspace{.7em}Partitions and image sharing} & \pageref{supp:splits-statistics}\\[2pt]
\hyperref[supp:tasks]{\textbf{\ref{supp:tasks} Task Definitions and Examples}} & \pageref{supp:tasks}\\[2pt]
\hyperref[supp:tasks-state]{\hspace{.7em}State tasks} & \pageref{supp:tasks-state}\\[2pt]
\hyperref[supp:tasks-identity]{\hspace{.7em}Identity tasks} & \pageref{supp:tasks-identity}\\[2pt]
\hyperref[supp:tasks-relation]{\hspace{.7em}Relation tasks} & \pageref{supp:tasks-relation}\\[2pt]
\hyperref[supp:tasks-composition]{\hspace{.7em}Composition tasks} & \pageref{supp:tasks-composition}\\[2pt]
\hyperref[supp:setup]{\textbf{\ref{supp:setup} Training and Evaluation Details}} & \pageref{supp:setup}\\[2pt]
\hyperref[supp:models-inference]{\hspace{.7em}Inference and scoring} & \pageref{supp:models-inference}\\[2pt]
\hyperref[supp:training-scope-protocol]{\hspace{.7em}SFT data and parameter updates} & \pageref{supp:training-scope-protocol}\\[2pt]
\hyperref[supp:posttraining-protocol]{\hspace{.7em}CoT and reinforcement learning} & \pageref{supp:posttraining-protocol}\\[2pt]
\hyperref[supp:linked-reward-design]{\hspace{.7em}Reward and optimization} & \pageref{supp:linked-reward-design}\\[2pt]
\end{tabular*}
\end{minipage}\hfill
\begin{minipage}[t]{.485\linewidth}\small
\begin{tabular*}{\linewidth}{@{}p{.82\linewidth}@{\extracolsep{\fill}}r@{}}
\hyperref[supp:matched-analyses]{\textbf{\ref{supp:matched-analyses} Additional Diagnostic Results}} & \pageref{supp:matched-analyses}\\[2pt]
\hyperref[supp:posttraining-groups]{\hspace{.7em}Training and complete-group results} & \pageref{supp:posttraining-groups}\\[2pt]
\hyperref[supp:same-view-joint]{\hspace{.7em}Same-view recognition and joint answers} & \pageref{supp:same-view-joint}\\[2pt]
\hyperref[supp:i2-condition-following]{\hspace{.7em}Selection under changed constraints} & \pageref{supp:i2-condition-following}\\[2pt]
\hyperref[supp:C1-fact-diagnostic]{\hspace{.7em}Attribute assistance and rephrasing} & \pageref{supp:C1-fact-diagnostic}\\[2pt]
\hyperref[supp:paired-uncertainty]{\hspace{.7em}Paired comparisons and uncertainty} & \pageref{supp:paired-uncertainty}\\[2pt]
\hyperref[supp:external-zero-shot]{\textbf{\ref{supp:external-zero-shot} External Evaluation}} & \pageref{supp:external-zero-shot}\\[2pt]
\hyperref[supp:external-data]{\hspace{.7em}Benchmarks and evaluation scope} & \pageref{supp:external-data}\\[2pt]
\hyperref[supp:kiva-answer-format]{\hspace{.7em}KiVA answer formatting} & \pageref{supp:kiva-answer-format}\\[2pt]
\hyperref[supp:state-probes]{\textbf{\ref{supp:state-probes} Representation Analysis}} & \pageref{supp:state-probes}\\[2pt]
\hyperref[supp:activation-interventions]{\hspace{.7em}Activation interventions} & \pageref{supp:activation-interventions}\\[2pt]
\hyperref[fig:supp-state-probe-curves]{\hspace{.7em}Layerwise probe curves} & \pageref{fig:supp-state-probe-curves}--\pageref{fig:supp-compose-probe-curves}\\[2pt]
\hyperref[tab:joint-probe-depth]{\hspace{.7em}Complete probe scores} & \pageref{tab:joint-probe-depth}\\[2pt]
\hyperref[fig:state-probe-scatter-l12]{\hspace{.7em}Layer 12/24/36 visualizations} & \pageref{fig:state-probe-scatter-l12}--\pageref{fig:state-probe-scatter-l36}\\[2pt]
\end{tabular*}
\end{minipage}
\end{minipage}}]
\clearpage
\twocolumn[{\begin{minipage}{\textwidth}
\centering
\setcounter{figure}{0}
\includegraphics[width=.48\linewidth]{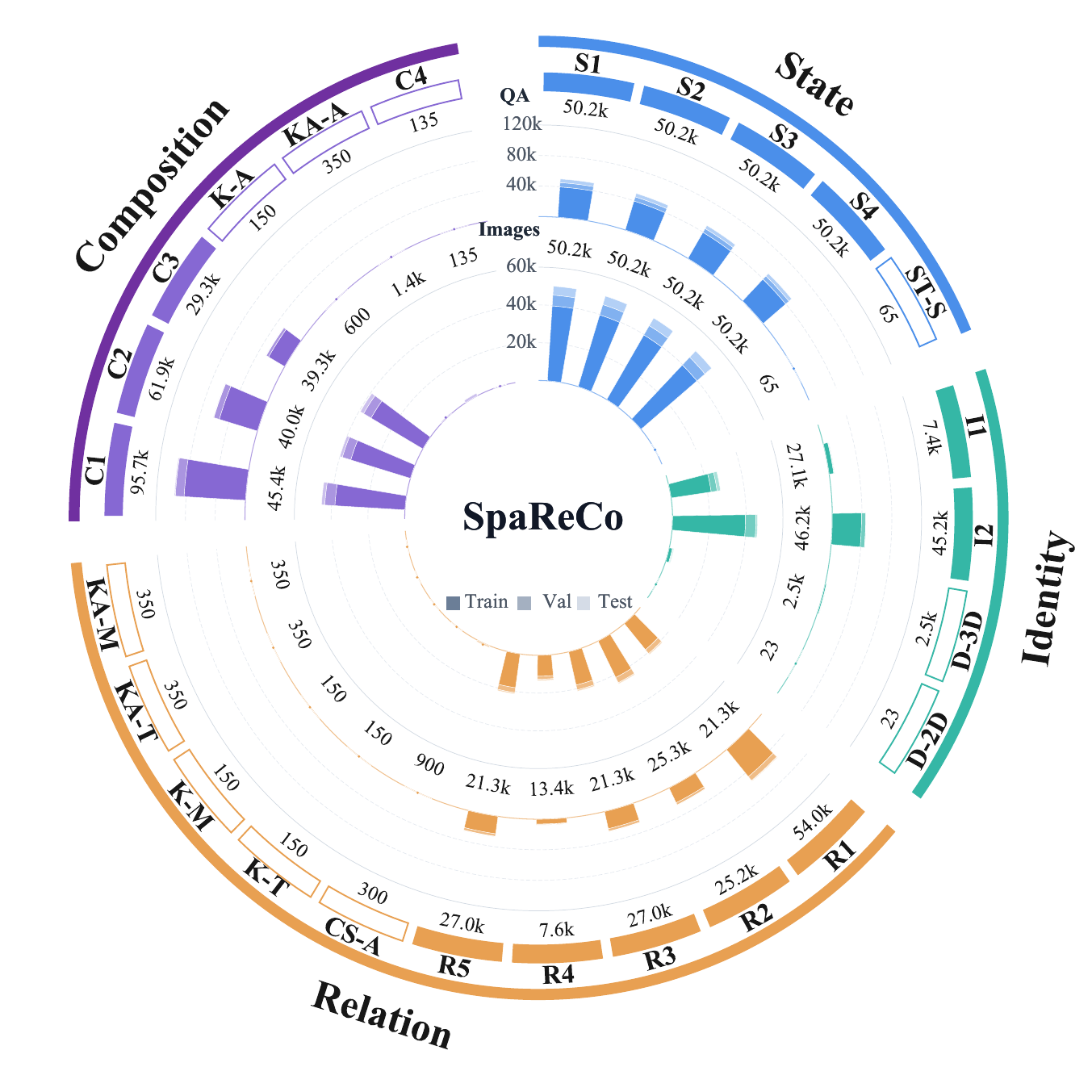}\hfill
\includegraphics[width=.48\linewidth]{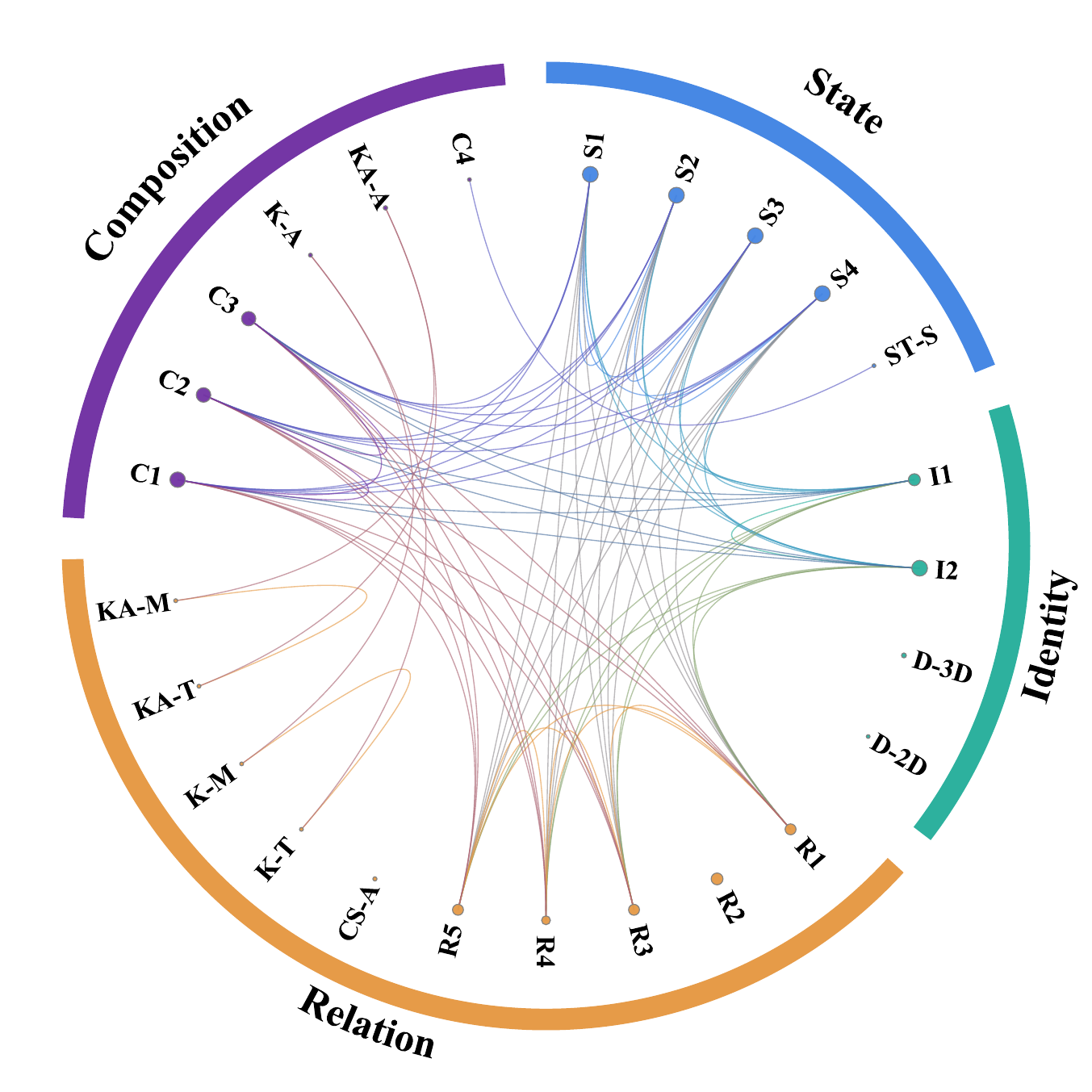}
\captionof{figure}{Question and image counts by task (left) and links between
tasks sharing input images (right).}
\label{fig:task-distributions}\label{fig:supp-task-distributions}
\end{minipage}\vspace{1em}}]
\section{Benchmark Construction}
\label{supp:data}\label{cvpr:supplement-start}
\label{supp:benchmark-coverage}
Fig.~\ref{fig:supp-task-distributions} summarizes the dataset by task.
The left panel separates question and image counts for the core tasks
into training, validation, and test splits. In the right panel,
links connect tasks that reuse input images. For example, horizontal
facing, viewing band, and joint state reuse the same object views, so
their answers can be compared on the same visual input.
\mbox{Appendix~\ref{supp:external-zero-shot}} describes the transfer benchmarks.

\subsection{Source Datasets and Task Coverage}
\label{supp:reference}
Fig.~\ref{fig:supp-source-task-map} maps the six source collections to
the 14 core tasks and groups those tasks by spatial ability. It also
shows where the selected external benchmarks fit within these groups.
The counts below refer to original views or standard renders used to
label object states. The release also includes task-specific renders.

\begin{figure*}[t]
\centering
\includegraphics[width=\linewidth]{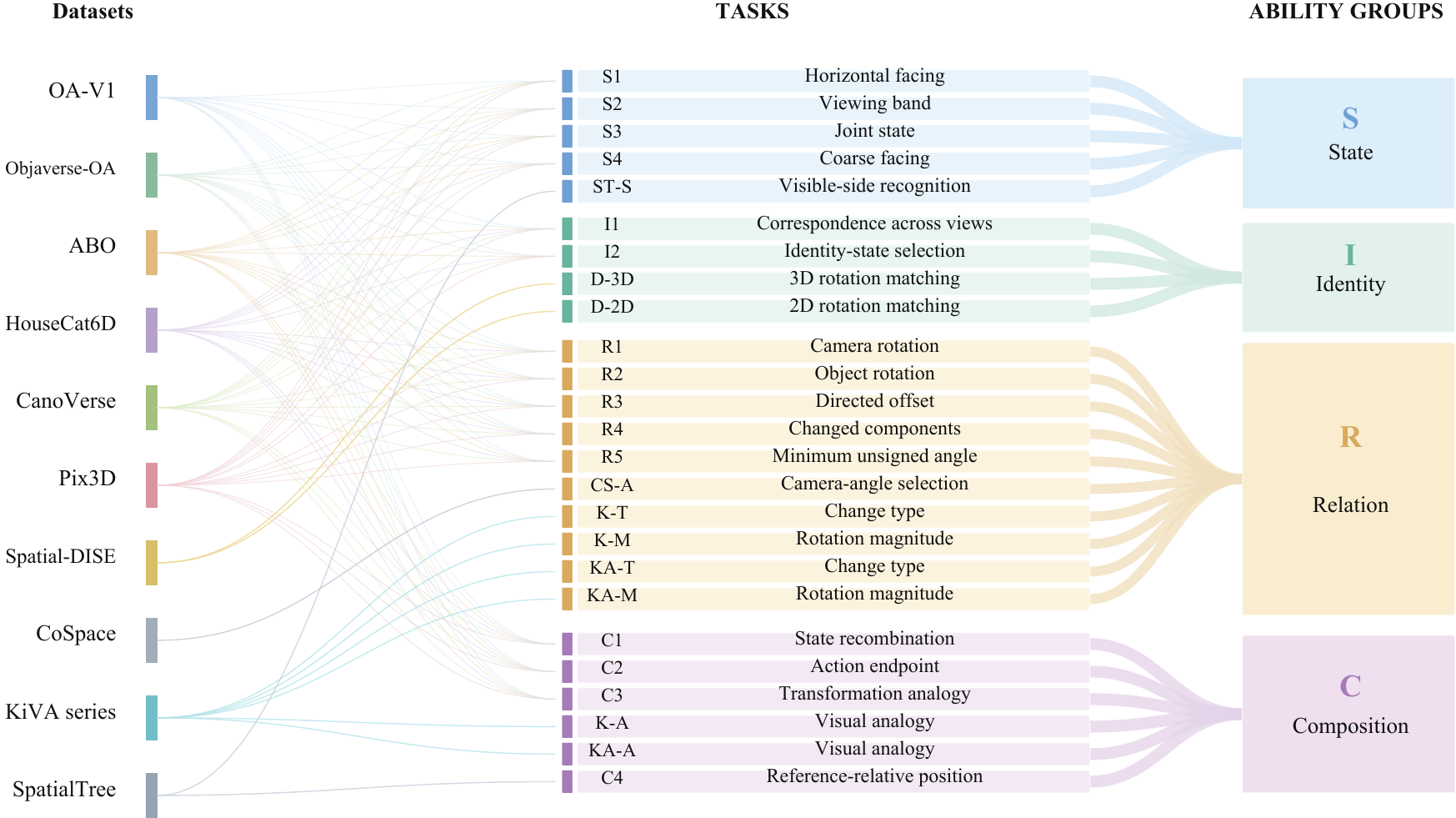}
\caption{Data sources for the SpaReCo-Bench core tasks and selected
external evaluations. Links connect each source to its tasks and each
task to its ability group.}
\label{fig:supp-source-task-map}
\end{figure*}

\paragraph{OA-V1}
OA-V1~\citep{wang2024orient} provides object identities and continuous
camera annotations. Filtering by angle and visibility leaves 21,079 original views of
1,500 objects.

\paragraph{Objaverse-OA}
Aligned Objaverse~\citep{deitke2023objaverse} assets yield 4,704 controlled
renders from 196 objects. Before splitting, we use the original
object IDs to identify assets shared across collections derived from Objaverse.

\paragraph{ABO}
ABO~\citep{collins2022abo} supplies 4,776 renders of 199 products.
State and motion labels combine asset-to-render transforms with corrected
semantic-front alignment.

\paragraph{HouseCat6D}
HouseCat6D~\citep{jung2024housecat6d} supplies geometry for 984 isolated
renders of 41 objects, with geometry axes and semantic fronts assigned separately.

\paragraph{CanoVerse}
CanoVerse~\citep{jin2026canoverse} supplies 20,496 views of 854 aligned
objects, each with source alignment and coordinate conversion metadata.

\paragraph{Pix3D}
Pix3D~\citep{sun2018pix3d} supplies 4,800 CAD renders of 200 objects.
CAD identifiers establish cross-view correspondence, while category, shape,
and symmetry guide distractor selection.

\subsection{Annotation and View Eligibility}
\label{supp:annotation-construction}
For object $o$ at aligned camera azimuth $\phi$ and elevation $e$, a view $x(o,\phi,e)$ receives the state label

\begin{equation}
y(x)=(b(x),h(x)),\qquad h\in\mathcal H,\quad
b\in\{\mathrm{above},\mathrm{level},\mathrm{below}\}.
\end{equation}

The vocabulary $\mathcal H$ contains eight directions at $45^\circ$
increments. Front points toward the viewer, with left and right in the
viewer's frame. The three bands $\mathcal B=\{\mathrm{above},\mathrm{level},\mathrm{below}\}$
produce 24 joint states $\mathcal C=\mathcal B\times\mathcal H$ (C24).
We denote an eligible view with these attributes by $x(o,h,b)$.

Source-specific front alignment converts azimuth to semantic facing.
Camera azimuth $\alpha$ and object yaw $\theta$ are counterclockwise
from above, while image-plane roll is clockwise. Controlled rendering targets
$45^\circ$ azimuth steps and elevations of $0^\circ$ and $\pm45^\circ$.

For a horizontal label, the aligned azimuth must lie within $5^\circ$
of the corresponding direction. Level views satisfy $|e|\leq15^\circ$,
and views from above or below satisfy $30^\circ\leq|e|\leq60^\circ$
with the corresponding sign. Pairs used to test horizontal motion share
a viewing band. The elevation difference and the deviation from the
target relative angle must each be at most $5^\circ$. We also check
front visibility and symmetry.

\paragraph{Visual review coverage.}
\label{supp:quality-coverage}
We visually screened 33 construction questions across all six sources
and 14 tasks with the reference answers visible. We retained 26 as clear
and flagged seven as uncertain. Four of the screened questions appear in
the core test set, including one uncertain S4 question. The flags record
uncertainty about semantic fronts, symmetry, and visible motion.

\subsection{Core Partitions and Image Sharing}
\label{supp:evaluation-data}\label{supp:splits-statistics}
The core test set has 24,992 questions across 14 tasks. Training,
validation, and test contain 61,310, 8,800, and 5,308 distinct input image
paths, respectively. We count each path once within a split or task.
State, Identity, Relation, and Composition contribute 18,776, 800,
3,016, and 2,400 test questions, respectively.
The splits share no object identities, image paths, or image content.
\mbox{Appendix~\ref{supp:tasks}} gives the test counts for individual tasks.

\subsection{Question Records and Sampling}
We stratify sampling by task, source, state, and transformation, and
stratify relation pairs by object and angle. We verify view eligibility,
candidate uniqueness, and group completeness. We exclude duplicate
correct images and records with multiple annotation matches. Each record
preserves image order, source IDs, and the correspondence between the
target and the shuffled options. For C3, we flag symmetry that makes
candidate views visually equivalent.

\section{Task Definitions and Examples}
\label{supp:tasks}
The model receives the images in order, the instruction, and the
options. Each task uses an operator $F_t$ to obtain the target from
the instruction $\eta_q$ and annotations $z_q$. The permutation
$\pi_q$ maps that target to the displayed answer letter.

\begin{equation}\label{eq:supp-answer-map}
  a_q=\pi_q\bigl(F_t(z_q,\eta_q)\bigr).
\end{equation}

The examples show the answers and the targets used in CoT training.

\subsection{State Tasks}
\label{supp:tasks-state}
Each of S1--S4 contains 4,694 test questions over 4,694 distinct image paths. For a single view $x$, the four targets are

\begin{equation}\label{eq:supp-state-targets}
\begin{aligned}
F_{\mathrm{S1}}(x)&=h(x), &F_{\mathrm{S2}}(x)&=b(x),\\
F_{\mathrm{S3}}(x)&=(b(x),h(x)),
&F_{\mathrm{S4}}(x)&=g(h(x)).
\end{aligned}
\end{equation}

The mapping $g$ groups facing directions into front, side, and back.
All four prompts query the shared view independently, as illustrated in
Fig.~\ref{fig:example-state}. State-task scores use exact accuracy
and class-balanced accuracy where indicated.

\subsubsection{S1: Horizontal facing}

S1 selects the direction of the object's semantic front relative to the
viewer from the eight labels in $\mathcal H$, across eligible viewing bands.

\taskstart{S2: Viewing band}

S2 selects above, level, or below for camera elevation relative to the
object's horizontal plane.

\taskstart{S3: Joint state}

S3 selects one of the 24 combinations in $\mathcal B\times\mathcal H$,
with band first. Exact accuracy requires both attributes to match.
Class-balanced accuracy weights the eligible joint labels equally.
We split a predicted state into its facing direction and viewing band
to compare each attribute with the answer to the corresponding S1 or
S2 question.

\taskstart{S4: Coarse facing}

S4 maps horizontal facing to a coarse group independently of elevation.

\[
g(h)=\begin{cases}
\text{front group},&h\in\{\text{front},\text{front left},\text{front right}\},\\
\text{side group},&h\in\{\text{left},\text{right}\},\\
\text{back group},&h\in\{\text{back},\text{back left},\text{back right}\}.
\end{cases}
\]

Uniform direction coverage gives a $3:2:3$ ratio of front, side, and
back labels. Class-balanced accuracy weights those groups equally.
We apply $g$ to the S1 answer to compare it with the direct S4 answer.

\subsection{Identity Tasks}
\label{supp:tasks-identity}
Fig.~\ref{fig:example-i1} shows the two identity tasks. I1 and I2 each contain 400 test questions, with 1,805 and 881 distinct image paths, respectively. Given query $x_q$, candidates $x_j$, owner $o(x)$, and requested state $s^\star$, the match sets are

\begin{equation}\label{eq:supp-identity-targets}
\begin{aligned}
\mathcal J_{\mathrm{I1}}
  &=\{j:o(x_j)=o(x_q)\},\\
\mathcal J_{\mathrm{I2}}
  &=\{j:o(x_j)=o(x_q),\ y(x_j)=s^\star\}.
\end{aligned}
\end{equation}

\subsubsection{I1: Correspondence across views}

The gallery contains a new view of the query instance and three distractor
owners, drawn from the same category when available. Viewpoints vary
across eligible states. The task uses four-way accuracy.

\taskstart{I2: Identity-state selection}

The query is a separate view of object $o$. The four candidates show
each of two objects $o,o'$ in each of two states $s_a,s_b$. Two
candidates match the object and two match the requested state.
One satisfies both. The paired questions request the two states
in turn from the same gallery.

\subsection{Relation Tasks}
\label{supp:tasks-relation}
Fig.~\ref{fig:example-r1} shows how the relation tasks query image pairs.
R1--R5 contain 1,108, 400, 554, 400, and 554 test questions, over 681, 614, 681, 719, and 681 distinct image paths, respectively. For ordered views A and B, $\operatorname{wrap}(u)=u\bmod360^\circ$ and $q_{45}$ rounds to the nearest $45^\circ$. The camera and object offsets are

\begin{equation}\label{eq:supp-motion-targets}
  \begin{aligned}
  d_{\mathrm{cam}}&=q_{45}\!\left(\operatorname{wrap}(\alpha_B-\alpha_A)\right),\\
  d_{\mathrm{obj}}&=q_{45}\!\left(\operatorname{wrap}(\theta_B-\theta_A)\right).
  \end{aligned}
\end{equation}

R1, R3, and R5 can share a pair and ask for different representations of its offset.

\subsubsection{R1: Camera rotation}

R1 compares camera views of a fixed object at matched elevation and band.
For directed offset $d$, the shortest turn is counterclockwise $d$ for
$0<d<180^\circ$, clockwise $360^\circ-d$ for $180^\circ<d<360^\circ$,
and undirected at $180^\circ$. Seven options cover both directions at
$45^\circ$, $90^\circ$, and $135^\circ$, plus a half-turn. 

\taskstart{R2: Object rotation}

R2 applies the shortest-turn rule to object yaw under a fixed camera.
Eligible pairs preserve image-formation conditions, including lighting
and background. Camera-orbit pairs require verified equivalence and sign
conversion through relative azimuth $\alpha-\theta$. The core label set contains seven nonzero classes.

\taskstart{R3: Directed offset}

R3 asks for the directed counterclockwise camera offset in the same fixed-object geometry as R1.

\[
y_{\mathrm{R3}}=(\alpha_B-\alpha_A)\bmod360^\circ.
\]

Options cover nonzero $45^\circ$ increments through $315^\circ$.
Matched R1/R3 pairs express the same offset in different forms.

\taskstart{R4: Changed components}

R4 compares the horizontal facing and viewing-band labels of two views of the same owner.

\[
e_h=\mathbf{1}[h_A\ne h_B],\qquad e_b=\mathbf{1}[b_A\ne b_B].
\]

The three classes are $(1,0)$, $(0,1)$, and $(1,1)$. Eligible pairs are
sampled by class and scored with exact accuracy and per-class recall.
Elevation may change within a band.

\taskstart{R5: Minimum unsigned angle}

R5 scores the smaller angular separation for offset $d$.

\[
m(d)=\min(d,360^\circ-d).
\]

R5 has four nonzero magnitudes. Converting an R1 or R3 offset to its
unsigned angle gives a value in the same label set.

\subsection{Composition Tasks}
\label{supp:tasks-composition}
Fig.~\ref{fig:example-c1} shows the three composition tasks.
C1--C3 contain 1,200, 600, and 600 test questions, over 1,780, 1,397, and 2,055 distinct image paths, respectively. Each task defines a predicate $\psi_t$ on one of four ordered candidates $z_j$ and the information in question $q$.

\begin{equation}\label{eq:supp-composition-target}
  \mathcal J_t(q)=\{j\in\{1,2,3,4\}:\psi_t(z_j,q)=1\}.
\end{equation}

Each question has one labeled answer.

\subsubsection{C1: State recombination}

Reference 1 supplies the facing direction and reference 2 the viewing
band. The references show different objects. The four candidates show
a third object at two facing directions in each of two viewing bands.
Each reference attribute matches two candidates.

\begin{equation}\label{eq:supp-c1-target}
  \mathcal J_{\mathrm{C1}}=
  \{j:h(z_j)=h(x_{\mathrm{ref1}}),\ b(z_j)=b(x_{\mathrm{ref2}})\}.
\end{equation}

Four questions vary reference attributes independently over fixed
candidate images and order. Reference 1's band and Reference 2's facing
are sampled independently of the target. Every reference combination
has a unique answer. Complete-group success requires all four answers.

\taskstart{C2: Action endpoint}

C2 gives a starting view and signed camera action $\delta$. Four candidates
show the same fixed object. The endpoint must match the quantized action
and satisfy the starting view's elevation constraint.

\begin{equation}\label{eq:supp-c2-target}
\begin{aligned}
\mathcal J_{\mathrm{C2}}=\bigl\{j:\;&
q_{45}\!\left(\operatorname{wrap}(\alpha_j-\alpha_{\mathrm{start}})\right)\\
&=q_{45}\!\left(\operatorname{wrap}(\delta)\right),\\
&b_j=b_{\mathrm{start}},\ |e_j-e_{\mathrm{start}}|\leq5^\circ
\bigr\}.
\end{aligned}
\end{equation}

Each question has one valid endpoint among four candidates.

\taskstart{C3: Transformation analogy}

Views A and B demonstrate a camera change. The model infers the angle and transfers it to view C of a different object.

\begin{equation}\label{eq:supp-c3-target}
\begin{aligned}
\delta_{AB}
  &=q_{45}\!\left(\operatorname{wrap}(\alpha_B-\alpha_A)\right),\\
\mathcal J_{\mathrm{C3}}
  &=\bigl\{j:
  q_{45}\!\left(\operatorname{wrap}(\alpha_j-\alpha_C)\right)=\delta_{AB},\\
  &\qquad b_j=b_C,\ |e_j-e_C|\leq5^\circ\bigr\}.
\end{aligned}
\end{equation}

The demonstrated offset determines an endpoint in the gallery, with
symmetry-induced visual equivalences recorded in ambiguity annotations.
A paired C2 question states the same action and shares the start and
gallery. C2 uses five images and C3 seven, including the demonstration pair.

\taskfamilyexample{1}{Horizontal facing (S1), Viewing band (S2), Joint state (S3), Coarse facing (S4).}{\label{fig:example-s1}\label{fig:example-state}\label{fig:example-s2}\label{fig:example-s3}\label{fig:example-s3-cot}\label{fig:example-s4}}
\taskfamilyexample{2}{Correspondence across views (I1), Identity-state selection (I2).}{\label{fig:example-i1}\label{fig:example-i2}}
\taskfamilyexample{3}{Camera rotation (R1), Object rotation (R2), Directed offset (R3), Changed components (R4), Minimum unsigned angle (R5).}{\label{fig:example-r1}\label{fig:example-r2}\label{fig:example-r3}\label{fig:example-r4}\label{fig:example-r5}}
\taskfamilyexample{4}{State recombination (C1), Action endpoint (C2), Transformation analogy (C3).}{\label{fig:example-c1}\label{fig:example-c2}\label{fig:example-c3}}
\section{Training and Evaluation Details}
\label{supp:setup}

\subsection{Core-Task Inference and Scoring}
\label{supp:models-inference}\label{supp:reproducibility}
Open-weight baselines receive the full input and use greedy decoding restricted to one option letter followed by
an end token. Qwen-based baselines use a budget of 262,144 pixels per image.
The unadapted Qwen2.5-VL-3B~\citep{bai2025qwen25vl} scores 25.25\% on C1
under this protocol.

For matched diagnostics, the unadapted model and the SpaReCo checkpoints
use greedy decoding with a 256-token limit, a budget of 131,072 pixels per
image, and semantic scoring. Under this protocol, the unadapted
model scores 27.33\% on unassisted C1. The scorer matches the selected
option to the target and counts invalid answers as incorrect.

The direct-answer \sparecoSFT{} model returns the option text in a JSON
field. \sparecoCoT{} and \sparecoRL{} produce an explanation in \texttt{<think>} and the selected option text in
\texttt{<answer>}. Fig.~\ref{fig:example-s3-cot} shows an S3 example. Seven
responses from \sparecoCoT{} reached the output limit, all on C3.

GPT-6 Astra~\citep{openai2026astra} selects an option letter in Work, with
questions sharing context within each chat batch. Its reported totals
include questions flagged for image display problems or answer exposure.

\subsection{SFT Data and Parameter Updates}
\label{supp:training-scope-protocol}\label{supp:training-conditions}
All-task SFT starts from Qwen2.5-VL-3B~\citep{bai2025qwen25vl}
with 3,000 questions per task and keeps question groups intact.
\sparecoSFT{} uses 10,500 updates over three epochs with a global batch of
12. The C1-only control starts from the same base model and matches that
training budget with three passes over 12,000 C1 questions and 6,000
additional presentations. The matched language-only and visual SFT controls each use 3,500 updates.

We adapt the language decoder with low-rank adapters
(LoRA~\citep{hu2021lora}, rank 16, $\alpha=32$, dropout 0.05) and keep its
pretrained weights frozen. The visual SFT and CoT stages also update the
vision encoder and merger; these modules remain frozen during language-only
SFT and GRPO. For SFT, AdamW~\citep{loshchilov2017adamw}
uses learning rates of $10^{-5}$ for the adapters and $10^{-6}$ for the
visual modules, weight decay 0.01, gradient clipping at 1, and no warmup.
We run each control once. The loss supervises the assistant answer and
end token.

\clearpage

\subsection{CoT Supervision and Reinforcement Learning}
\label{supp:posttraining-protocol}
CoT supervision derives explanations from annotated states,
transformations, and candidate identities. \mbox{Appendix~\ref{supp:tasks}} shows examples.
\sparecoCoT{} continues from \sparecoSFT{}, and \sparecoRL{} continues
from \sparecoCoT{}. Each stage uses 3,500 updates on 42,000 questions
with the task balance and batch size of SFT.

\subsection{GRPO Reward and Optimization Details}
\label{supp:linked-reward-design}
We sample $K=4$ responses per question. The answer reward adds binary
correctness to attribute agreement weighted by $\alpha=0.25$.
Advantages normalize this reward by its within-question sample mean and
standard deviation, with $\varepsilon=10^{-4}$ in the denominator.
Separately centered relation and complete-group credits are added with
weights $\lambda_i=0.25$ and $\gamma=0.25$. For C2/C3, $\lambda_i=0$
because endpoint agreement duplicates pair correctness. Complete-group
credit multiplies a response's correctness by the empirical correctness
rates of the other questions in its group.
The attribute reward averages agreement over attributes that vary across
the legal candidates. For zero and half turns, the direction component is
omitted. An invalid selected option receives zero answer-correctness and
attribute rewards.

State relations connect S1/S3, S2/S3, S1/S4, and S3/S4 on the same
image. R1/R3/R5 questions are grouped when their ordered image pairs
match. I2 pairs share a candidate gallery and change the requested state.
C1 question pairs differ in one requested attribute within the same
gallery. The groups $U_i$ comprise S1/S2/S3 triples,
R1/R3/R5 questions with the same image pair, I2 pairs, C1 quadruples,
and available C2/C3 pairs.

GRPO~\citep{shao2024deepseekmath} uses AdamW~\citep{loshchilov2017adamw}
with a constant learning rate of $10^{-6}$, weight decay 0.01, gradient
clipping at 1, and no warmup. The objective uses a clip parameter of $0.2$
and no KL penalty. Rollouts sample at temperature 1 without top-$k$ or
top-$p$ filtering. Responses truncated at 256 tokens are excluded from
the policy loss.

\begin{table*}[!t]
\centering\normalfont\normalsize
\caption{Accuracy (\%) across SpaReCo training conditions. Avg. is the unweighted mean across 14 tasks. Best and second-best scores in each column are bold and underlined, respectively.}
\label{tab:posttraining}
\setlength{\tabcolsep}{0.8pt}
\renewcommand{\arraystretch}{1.16}

\begin{tabularx}{\linewidth}{@{}>{\raggedright\arraybackslash}p{0.205\linewidth}*{15}{>{\raggedleft\arraybackslash}X}@{}}
\toprule
\multirow{2}{*}{Method} & \multicolumn{4}{c}{\textbf{State}} & \multicolumn{2}{c}{\textbf{Identity}} & \multicolumn{5}{c}{\textbf{Relation}} & \multicolumn{3}{c}{\textbf{Composition}} & \multicolumn{1}{c}{\multirow{2}{*}{Avg.}}\\
\cmidrule(lr){2-5}\cmidrule(lr){6-7}\cmidrule(lr){8-12}\cmidrule(lr){13-15}
 & S1 & S2 & S3 & S4 & I1 & I2 & R1 & R2 & R3 & R4 & R5 & C1 & C2 & C3 & \\
\midrule
Qwen2.5-VL-3B~\citep{bai2025qwen25vl} & 12.76 & 40.90 & 4.69 & 36.96 & 61.75 & 36.25 & 15.43 & 12.25 & 14.44 & 31.00 & 29.60 & 27.33 & 27.83 & 22.83 & 26.72\\
\rowcolor{TableBand}
\sparecoSFTL{} & 27.69 & 65.89 & 15.36 & 49.38 & 90.75 & 58.00 & 21.12 & 21.00 & 20.76 & 41.75 & 35.20 & 35.08 & 34.00 & 26.17 & 38.73\\
\rowcolor{TableBand}
\sparecoSFT{} & 45.01 & 86.05 & 36.83 & 66.89 & \textbf{92.50} & \underline{83.50} & \underline{34.48} & \textbf{35.50} & 33.94 & \underline{73.00} & \textbf{63.18} & 68.42 & \textbf{54.17} & \textbf{43.17} & 58.33\\
\rowcolor{TableBand}
\sparecoCoT{} & \underline{52.28} & \textbf{88.56} & \underline{42.52} & \underline{71.41} & \textbf{92.50} & \textbf{83.75} & \textbf{35.02} & \underline{35.25} & \textbf{35.20} & 72.00 & 59.93 & \underline{70.08} & \underline{53.00} & 40.50 & \underline{59.43}\\
\rowcolor{TableBand}
\sparecoRL{} & \textbf{53.07} & \underline{88.50} & \textbf{43.67} & \textbf{71.54} & \underline{91.75} & 83.25 & 34.39 & 34.50 & \underline{34.30} & \textbf{76.50} & \underline{60.65} & \textbf{71.33} & \textbf{54.17} & \underline{41.67} & \textbf{59.95}\\
\bottomrule
\end{tabularx}
\end{table*}

\Needspace{5\baselineskip}
\section{Additional Diagnostic Results}
\label{supp:matched-analyses}
We examine how training affects accuracy across tasks and success on
linked sets of questions.
\subsection{Training Conditions and Complete-Group Accuracy}
\label{supp:posttraining-groups}
Average accuracy rises from 58.33\% for \sparecoSFT{} to 59.43\% for
\sparecoCoT{} and 59.95\% for \sparecoRL{}. Tab.~\ref{tab:posttraining}
shows how these changes vary by task and includes the separate
language-only \sparecoSFTL{} control (38.73\%).

Complete-group accuracy changes unevenly from \sparecoCoT{} to \sparecoRL{}. More state triples
are fully correct (1,584 to 1,734 of 4,694, or 33.75\% to 36.94\%).
The gains are smaller for C1 (127 to 132 of 300, or 42.33\% to 44.00\%)
and C2/C3 (162 to 170 of 600, or 27.00\% to 28.33\%). Both models answer
146 of 200 I2 pairs correctly (73.00\%).

\subsection{Same-View Recognition and Joint Decisions}

\label{supp:same-view-joint}\label{sec:joint-metrics}
S1/S2/S3 triples use the same image, object, and semantic frame,
with each prompt answered independently. For views $V$, let $A_m$
contain cases with both separate answers correct and $J_m$ contain
cases with the joint answer correct. Recognition coverage and conditional
joint error are
\begin{equation}
 \operatorname{Cov}(m)=\frac{|A_m|}{|V|},\qquad
 \operatorname{Err}_{\mathrm{joint}}(m)
 =\frac{|A_m\setminus J_m|}{|A_m|}.
\end{equation}
Conditional joint accuracy (CA) is $|A_m\cap J_m|/|A_m|$, the complement
of this error. Because recognition success depends on the model,
the denominator can change after training. We therefore also evaluate
joint answers on the same views whose component answers become correct,
$A_{m'}\setminus A_m$.

On the 4,694 shared views, DORI-3B~\citep{nichols2025dori} and
EgoOrient-2B~\citep{jung2025egoorient} answer all three questions correctly
on 98 and 22 views, yielding 2.09\% and 0.47\%, respectively.
HiSpatial-3B~\citep{liang2026hispatial} and Qwen3.5-27B~\citep{qwen3.5}
succeed on 90 and 382 views, yielding 1.92\% and 8.14\%.
Spatial-DISE-7B~\citep{huang2026spatialdise} and SpaReCo-3B-SFT (L)
succeed on 80 and 450 views, yielding 1.70\% and 9.59\%.
SpaReCo-3B-RL and GPT-6 Astra~\citep{openai2026astra} succeed on 1,734
and 2,566 views, yielding 36.94\% and 54.67\%.
Partial Group Accuracy counts views with at least two correct answers
among S1, S2, and S3, including views where S1 and S2 are correct and
S3 is incorrect.

For C1, none of the three direct-answer models answers all ten component
questions correctly on any instance, so conditional joint error is undefined.
Among 94 C3 targets with corresponding component questions, Qwen2.5-VL-3B,
\sparecoSFTL{}, and C1-only adaptation
satisfy both component conditions on 4, 3, and 4 targets. The C1 attribute
intervention covers all C1 test questions.

\label{supp:same-view-transitions}
Among views whose S1 and S2 answers become correct under \sparecoSFTL{},
56.4\% receive an incorrect S3 answer after training.

\subsection{I2 Selection under Changing Constraints}
\label{supp:i2-condition-following}
The 200 I2 pairs each request two states of the same identity from a fixed
gallery. Pair success requires both requested states to be selected.
We count a repeated choice when both answers select the same image.

At 3,500 updates, the language-only \sparecoSFTL{} control and the visual
SFT checkpoint both reach about 89\% identity accuracy. The visual checkpoint
raises question accuracy from 58.00\% to 76.25\% and complete-pair accuracy
from 29.50\% to 58.00\%, relative to the language-only control. The 10,500-update
\sparecoSFT{} model reaches 83.50\% question accuracy and 72.00\% complete-pair accuracy.

\subsection{C1 Attribute Assistance and Rephrasing}
\label{supp:focused-diagnostics}\label{supp:C1-fact-diagnostic}
\paragraph{Intervention settings.}
\label{supp:fact-assisted-protocol}\label{supp:input-intervention-protocol}
C1 attribute assistance appends the facing and viewing band of both
references and all four candidates. Images and option order are fixed,
and predictions are paired by question ID. The conjunction of the supplied
attributes identifies the correct candidate.

We pair each modified question with its original and use the same scorer.
Reordering rotates the options and remaps the correct letter. Rephrasing
changes the wording while preserving the request, images, and option
order. For the C3 diagnostic, we select the 94 questions before modifying
them and retain their original groups.

\paragraph{Results.}
On original inputs, Qwen2.5-VL-3B and \sparecoSFTL{} score 27.33\% and 35.08\%.
With annotated attributes, they score 86.50\% and 60.17\%, respectively.
The C1-specialized control reaches 83.17\% with explicit attributes.
The improvement from attribute assistance is 34.08 percentage points
smaller for \sparecoSFTL{} than for Qwen2.5-VL-3B. The 95\% interval for this
difference is $[-40.54,-28.26]$ percentage points.

Meaning-preserving rephrasing reduces the C1-specialized control's
accuracy from 49.17\% to 41.33\% with the same images, candidate order,
and target requirements. This comparison evaluates wording sensitivity
separately from the attribute-assistance condition.

\subsection{Paired Comparisons and Uncertainty}
\label{supp:paired-uncertainty}
We bootstrap groups of questions connected by shared objects and keep all
predictions for each question together across models and input
conditions. The visual adaptation comparison and the comparison between
\sparecoCoT{} and \sparecoRL{} each use
28 such groups. Of 2,000 resamples, 1,964 include questions from
every task. C1 attribute assistance and rephrasing use the same 21
groups.

The intervals quantify variation across evaluation samples for the fixed
checkpoints. Per-task intervals are unadjusted. The C3 component subset,
same-view comparisons by model family, and four-target summaries are
descriptive.

\section{External Evaluation}
\label{supp:results}\label{supp:external-zero-shot}

\subsection{Benchmarks and Evaluation Scope}
\label{supp:external-data}
External evaluation tests transfer without benchmark-specific adaptation. SpinBench~\citep{zhang2026spinbench} uses all 2,739 released
test questions. RoboSpatial~\citep{song2025robospatial} uses the 123-question
Configuration split.

\paragraph{Source names and local aliases.}
\label{supp:external-task-names}
SpatialTree's~\citep{xiao2026spatialtree} \emph{Object Orientation} category under L1--Orientation
supplies the 65-question visible-side subset ST-S and the 135-question
reference-relative position subset C4.

D-3D and D-2D denote Spatial-DISE's~\citep{huang2026spatialdise} \emph{3D Rotation} and \emph{2D Rotation}
subsets. D-3D contains 353 questions from the official test split and
70 from the benchmark split, totaling 423. D-2D contains 23 benchmark
questions. CS-A denotes CoSpace's~\citep{zhu2025cospace} \emph{Rotation-Angle} (ROT-Ang)
task.

KiVA~\citep{yiu2025kiva} and KiVA-adults use selected 2D Rotation trials.
K-T/KA-T, K-M/KA-M, and K-A/KA-A denote \emph{Verbal Classification},
\emph{Verbal Specification}, and \emph{Visual Extrapolation}, respectively.
Verbal Specification asks for the rotation angle. Source questions,
options, and answer labels are retained.

SAT~\citep{ray2025sat} evaluates 150 real-image questions in both candidate orders, yielding
300 responses per model. The 3DSRBench~\citep{ma2025threedsrbench} circular release scores 11,686
rows as 5,157 native groups. OmniSpatial~\citep{jia2025omnispatialv1} uses one response per question
on all 1,533 questions.

\subsection{Benchmark-Specific Inference and Scoring}
We use each benchmark's released prompts and decoding settings. SpinBench~\citep{zhang2026spinbench},
SAT~\citep{ray2025sat}, and OmniSpatial~\citep{jia2025omnispatialv1} use
their respective answer extractors. EgoOrientBench~\citep{jung2025egoorient}
Verify uses strict scoring in batches of four questions. 3DSRBench~\citep{ma2025threedsrbench}
scores groups and uses the same circular release for Spatial-SSRL-3B~\citep{liu2026spatial},
Qwen2.5-VL-3B, and \sparecoRL{}. SpatialTree~\citep{xiao2026spatialtree} and Spatial-DISE~\citep{huang2026spatialdise}
score decoded answers after removing special tokens. On K-A and KA-A, we
read an explicit leading answer when present and otherwise use the released
extractor.

HiSpatial-3B~\citep{liang2026hispatial}
uses MoGe2~\citep{wang2025moge2} features estimated from RGB and a 100-token
generation limit. Its Verify scorer ignores the end token, yielding 13,344
correct answers out of 16,730.

\paragraph{HiSpatial-3B answer formatting on KiVA.}
\label{supp:kiva-answer-format}
For HiSpatial-3B~\citep{liang2026hispatial} on KiVA and
KiVA-adults~\citep{yiu2025kiva}, we convert unambiguous final answers to the
expected option format and retain the original response when no unique
answer can be extracted. For example, \texttt{A} is mapped to \texttt{(A)}.
Across 1,500 responses, this changes the number parsed from 26 to 323 and
the number scored correct from 5 to 79. The six HiSpatial-3B
external-evaluation scores use this normalization.

\subsection{Additional External Results}
On EgoOrientBench~\citep{jung2025egoorient} Choose, Qwen2.5-VL-3B scores
3.14\% and \sparecoRL{} scores 9.61\%. The authors' tuned InternVL2-4B scores 31.4\% under their released protocol.

\section{Representation Analysis}
\label{supp:state-probes}
The probes test whether spatial labels can be read out at different
decoder depths. Fig.~\ref{fig:supp-state-probe-curves} tracks facing,
viewing band, and joint-state scores by layer, while
Fig.~\ref{fig:supp-coarse-identity-probe-curves} covers coarse facing and identity.
The curves for relation tasks span Figs.~\ref{fig:supp-relation-probe-curves}
and~\ref{fig:supp-relation-recombination-probe-curves}, with state recombination
in the latter. Fig.~\ref{fig:supp-compose-probe-curves} compares the probes
for action endpoints and transformation analogy.

For the state tasks, we use 768 views from 100 test objects, with 32 views per
joint state, and take the unit-normalized representation of the last
input token. In each of five folds split by object, we fit a standardizer
and a ridge classifier ($\alpha=100$) on the training folds. We report
accuracy for S1--S3 and mean class recall for S4. Among the additional
tasks, R3 and R5 also use mean class recall.

Tab.~\ref{tab:joint-probe-depth} reports state-task scores at three depths
for 18 models. On the same views and labels, the layer-24 S3 probe rises
from 33.46\% for \sparecoSFT{} to 35.16\% for \sparecoCoT{} and
35.42\% for \sparecoRL{}. For \sparecoRL{}, moving from layer 24 to 36
raises facing accuracy from 43.23\% to 44.27\%, while joint-state accuracy
falls from 35.42\% to 32.68\%. Facing and joint state thus show different
patterns of linear decodability across layers.

Figs.~\ref{fig:state-probe-scatter-l12}, \ref{fig:state-probe-scatter-l24},
and~\ref{fig:state-probe-scatter-l36} show how facing and joint-state
features are arranged at three decoder depths. The projections use separate
t-SNE~\citep{vandermaaten2008tsne} fits for each prompt and layer. The captions
specify the layers used for each model.

\subsection{Activation Interventions}
\label{supp:activation-interventions}
For S3, we pair views of 105 objects and replace the layer-24 residual at
the final prompt token with the corresponding activation from another view
of the same object. The donor changes either facing or viewing band while
keeping the other attribute fixed. Among pairs for which \sparecoRL{}
answers both views correctly, the expected joint-answer change occurs in
0/30 facing interventions and 0/42 viewing-band interventions. Replacing
the activation with that of a different object in the target state yields
1/30 and 0/42, respectively, while self-replacement preserves the original
answer in all 210 interventions for both models. Qwen2.5-VL-3B has only 0 and 1
eligible pairs for the two interventions, limiting a paired comparison.
This single-position intervention does not establish which internal
features the model uses to generate its answer.

\setlength{\dbltextfloatsep}{10pt plus 2pt minus 2pt}
\begin{figure*}[p]
\centering
\includegraphics[width=\linewidth]{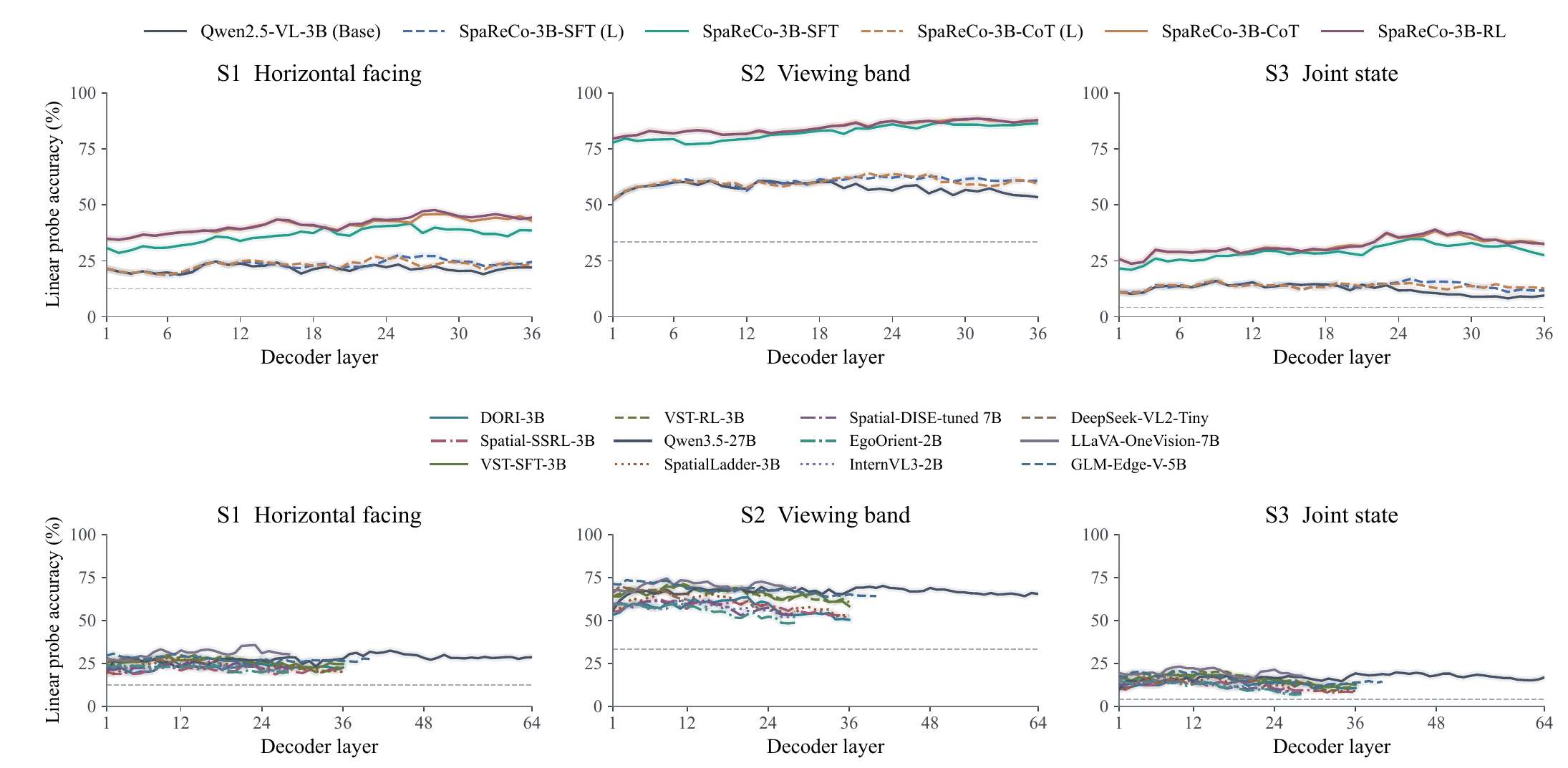}
\caption{Layer-wise linear probe accuracy on S1--S3. The upper row shows
Qwen2.5-VL-3B~\citep{bai2025qwen25vl} and SpaReCo checkpoints; the lower row shows external models.
Curves end at each model's final layer, and dashed lines mark uniform guessing.}
\label{fig:supp-state-probe-curves}

\end{figure*}

\begin{figure*}[p]
\centering
\includegraphics[page=2,width=\linewidth]{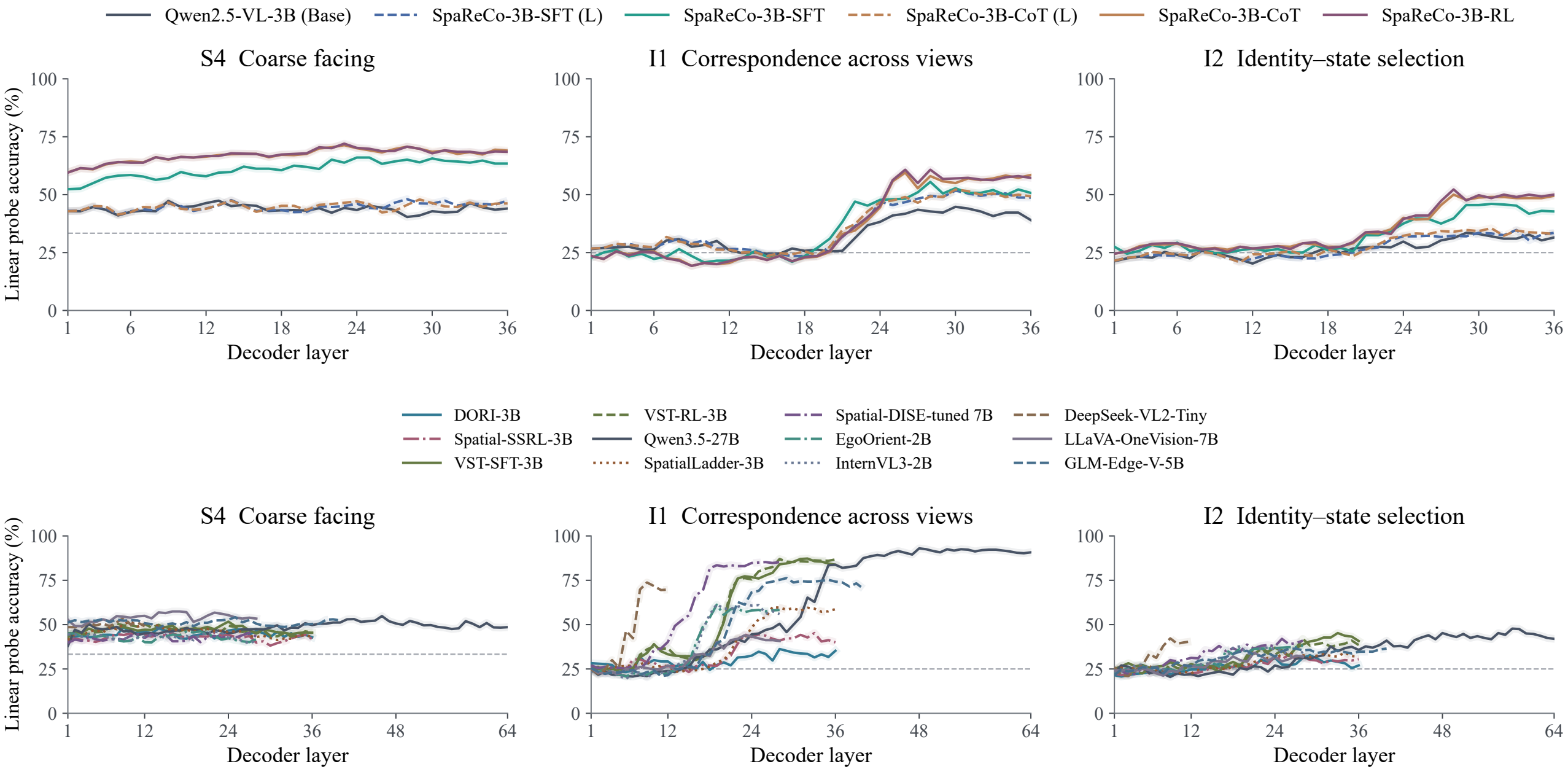}
\caption{Layer-wise linear probe scores on S4, I1, and I2. S4 reports mean class recall; I1 and I2 report accuracy.}
\label{fig:supp-coarse-identity-probe-curves}
\end{figure*}

\begin{figure*}[p]
\centering
\includegraphics[page=3,width=\linewidth]{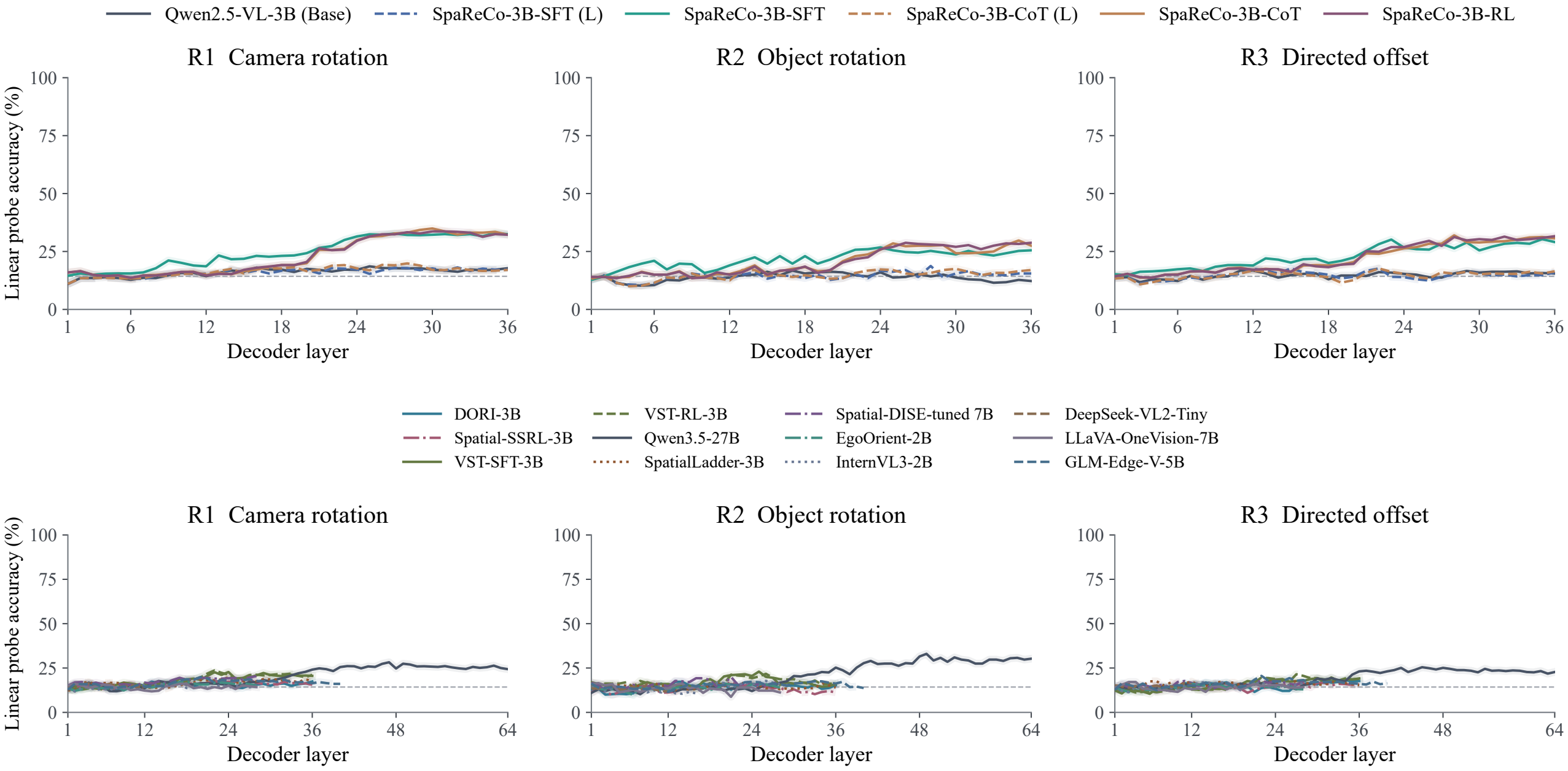}
\caption{Layer-wise linear probe scores on R1--R3. R1 and R2 report accuracy; R3 reports mean class recall.}
\label{fig:supp-relation-probe-curves}
\end{figure*}

\begin{figure*}[p]
\centering
\includegraphics[page=4,width=\linewidth]{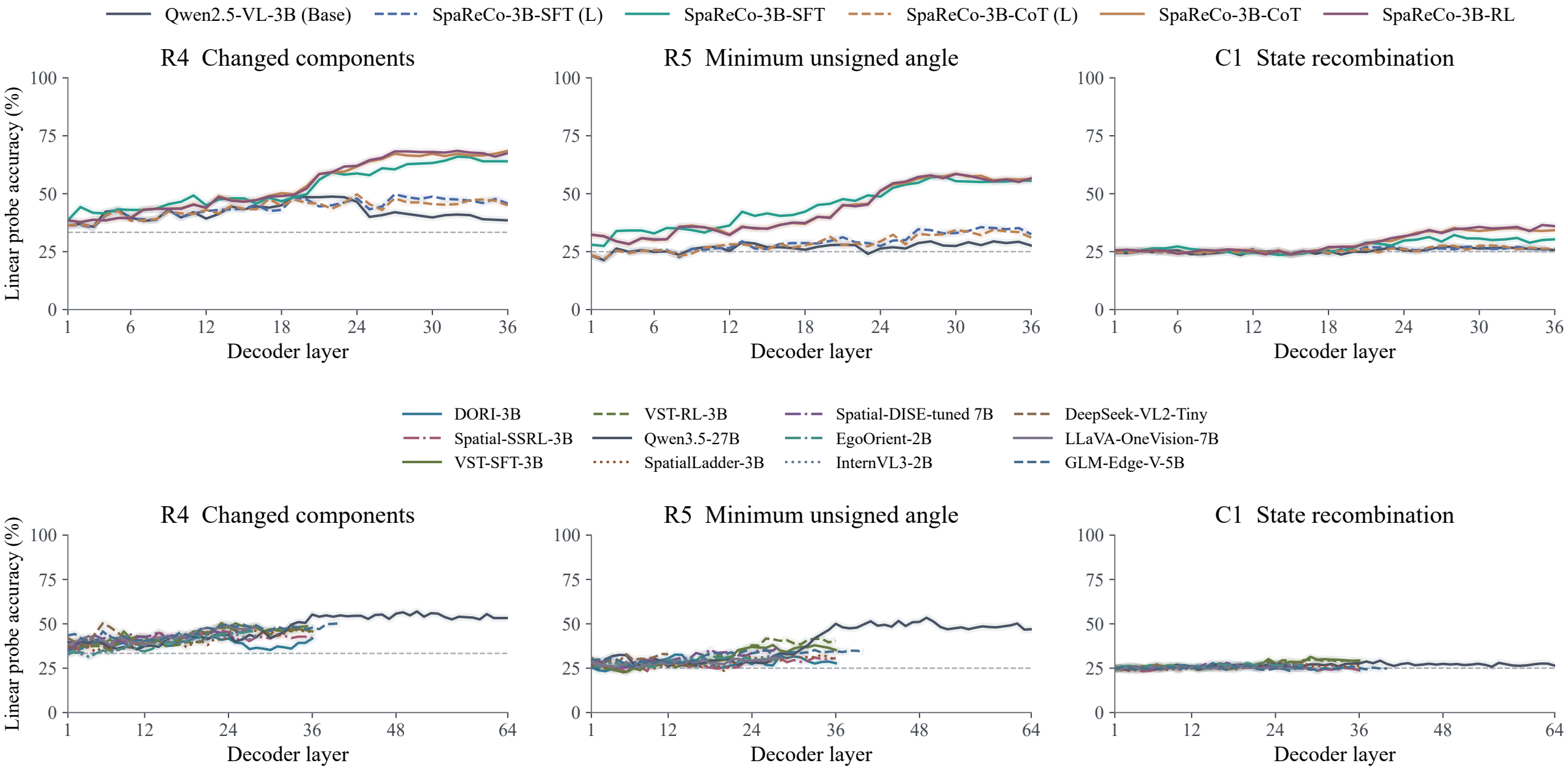}
\caption{Layer-wise linear probe scores on R4, R5, and C1. R5 reports mean class recall; R4 and C1 report accuracy.}
\label{fig:supp-relation-recombination-probe-curves}
\end{figure*}

\begin{figure*}[p]
\centering
\includegraphics[page=5,width=\linewidth]{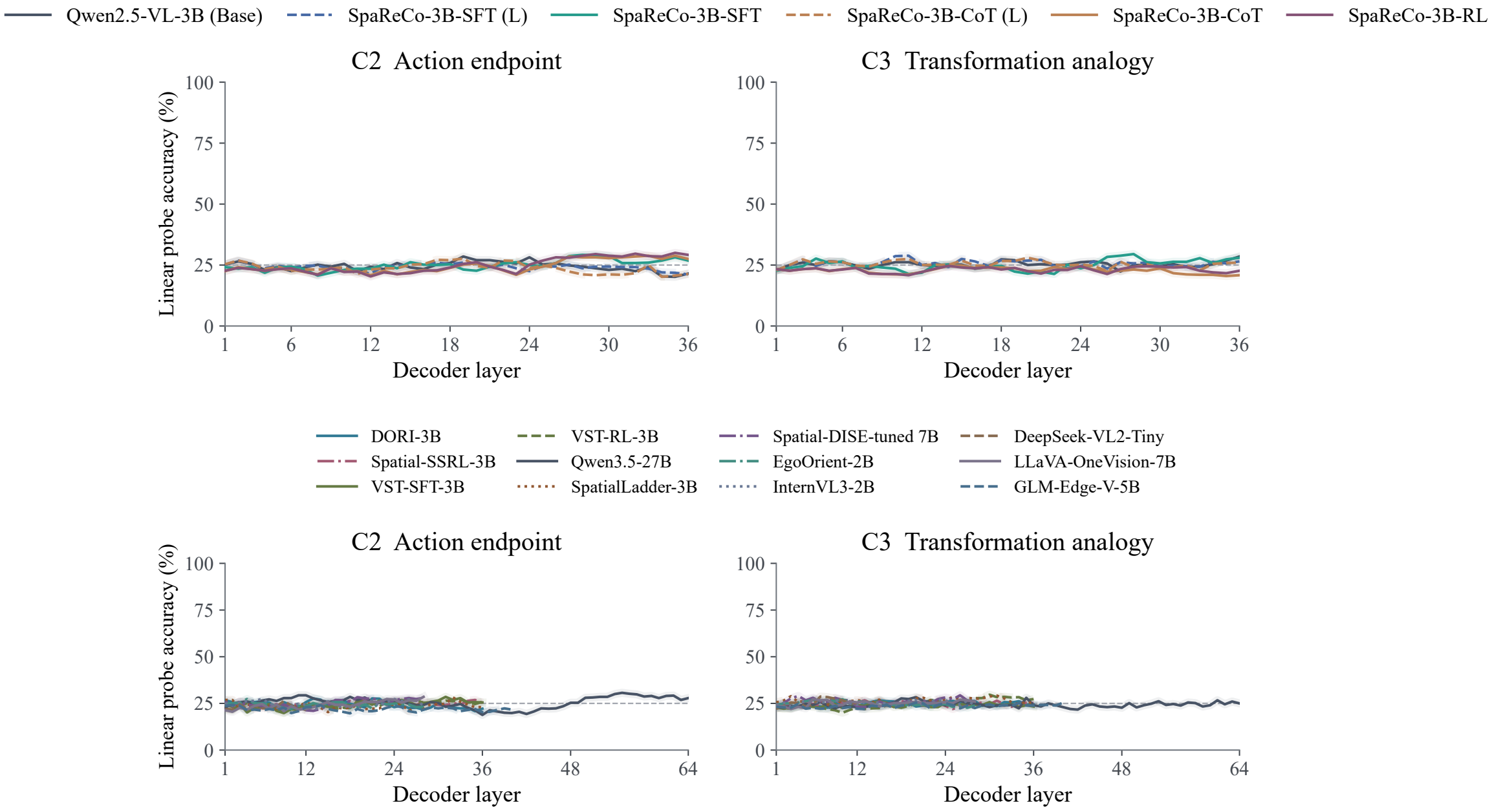}
\caption{Layer-wise linear probe accuracy on C2 and C3.}
\label{fig:supp-compose-probe-curves}
\end{figure*}

\clearpage
\begin{table*}[p]
\centering\normalfont\normalsize
\renewcommand{\arraystretch}{1.12}
\caption{Linear probe scores (\%). S1--S3 report accuracy; S4 reports mean class
recall. The Layers column specifies each model's evaluated depths. Best and
second-best scores in each column are bold and underlined, respectively.}
\label{tab:joint-probe-depth}
\begin{tabularx}{\textwidth}{@{}ll*{6}{>{\raggedleft\arraybackslash}X}@{}}
\toprule
 & & \multicolumn{3}{c}{S1: Facing} & \multicolumn{3}{c}{S2: Viewing band}\\
\cmidrule(lr){3-5}\cmidrule(lr){6-8}
Model & Layers & 12 & 24 & 36 & 12 & 24 & 36\\
\midrule
Qwen2.5-VL-3B~\citep{bai2025qwen25vl} & 12/24/36 & 23.83 & 22.14 & 22.01 & 57.16 & 56.38 & 53.39\\
InternVL3-2B~\citep{zhu2025internvl3} & 12/24/28 & 23.57 & 22.14 & 20.44 & 61.85 & 55.99 & 52.08\\
LLaVA-OneVision-7B~\citep{li2024llavaonevision} & 12/24/28 & 32.55 & 30.86 & 30.34 & 73.18 & 71.74 & 69.14\\
DeepSeek-VL2-Tiny~\citep{wu2024deepseekvl2} & 4/8/12 & 27.73 & 26.82 & 25.00 & 68.62 & 67.71 & 62.24\\
GLM-Edge-V-5B~\citep{thudm2024glmedge} & 12/24/36 & 29.69 & 27.99 & 26.30 & 68.49 & 67.97 & 65.23\\
EgoOrient-2B~\citep{jung2025egoorient} & 12/24/28 & 22.53 & 19.66 & 19.92 & 58.20 & 52.21 & 48.70\\
DORI-3B~\citep{nichols2025dori} & 12/24/36 & 23.70 & 24.87 & 22.53 & 59.51 & 60.03 & 50.39\\
Spatial-SSRL-3B~\citep{liu2026spatial} & 12/24/36 & 20.83 & 20.18 & 22.01 & 56.90 & 59.51 & 50.91\\
VST-SFT-3B~\citep{yang2025vst} & 12/24/36 & 26.69 & 26.04 & 24.61 & 69.14 & 64.84 & 58.33\\
VST-RL-3B~\citep{yang2025vst} & 12/24/36 & 29.04 & 25.91 & 22.14 & 70.44 & 65.23 & 60.68\\
Qwen3.5-27B~\citep{qwen3.5} & 12/24/36 & 22.92 & 26.95 & 27.60 & 65.62 & 67.45 & 67.19\\
SpatialLadder-3B~\citep{li2025spatialladder} & 12/24/36 & 27.73 & 22.01 & 19.92 & 65.62 & 57.42 & 52.99\\
Spatial-DISE-tuned 7B~\citep{huang2026spatialdise} & 12/24/28 & 23.57 & 22.01 & 21.09 & 59.11 & 57.42 & 55.08\\
\midrule
\rowcolor{TableBand}
\sparecoSFTL{} & 12/24/36 & 24.48 & 25.26 & 24.48 & 56.25 & 62.11 & 60.81\\
\rowcolor{TableBand}
\sparecoSFT{} & 12/24/36 & 33.85 & 40.49 & 38.54 & 79.43 & 85.94 & 86.33\\
\rowcolor{TableBand}
SpaReCo-3B-CoT (L) & 12/24/36 & 24.74 & 25.78 & 23.44 & 57.55 & 63.80 & 59.38\\
\rowcolor{TableBand}
\sparecoCoT{} & 12/24/36 & \underline{38.93} & \underline{42.84} & \underline{42.84} & \textbf{81.77} & \textbf{87.50} & \textbf{87.89}\\
\rowcolor{TableBand}
\sparecoRL{} & 12/24/36 & \textbf{39.19} & \textbf{43.23} & \textbf{44.27} & \underline{81.64} & \underline{87.37} & \underline{87.76}\\
\bottomrule
\end{tabularx}
\vspace{8pt}
\begin{tabularx}{\textwidth}{@{}ll*{6}{>{\raggedleft\arraybackslash}X}@{}}
\toprule
 & & \multicolumn{3}{c}{S3: Joint state} & \multicolumn{3}{c}{S4: Coarse facing}\\
\cmidrule(lr){3-5}\cmidrule(lr){6-8}
Model & Layers & 12 & 24 & 36 & 12 & 24 & 36\\
\midrule
Qwen2.5-VL-3B~\citep{bai2025qwen25vl} & 12/24/36 & 15.36 & 11.72 & 9.51 & 45.66 & 42.94 & 42.53\\
InternVL3-2B~\citep{zhu2025internvl3} & 12/24/28 & 13.02 & 8.98 & 7.94 & 41.49 & 41.03 & 39.76\\
LLaVA-OneVision-7B~\citep{li2024llavaonevision} & 12/24/28 & 22.14 & 21.35 & 17.71 & 54.57 & 55.27 & 53.18\\
DeepSeek-VL2-Tiny~\citep{wu2024deepseekvl2} & 4/8/12 & 18.23 & 15.36 & 12.63 & 50.06 & 50.35 & 48.67\\
GLM-Edge-V-5B~\citep{thudm2024glmedge} & 12/24/36 & 20.05 & 13.15 & 13.80 & 50.35 & 52.84 & 49.71\\
EgoOrient-2B~\citep{jung2025egoorient} & 12/24/28 & 12.89 & 8.85 & 7.03 & 38.48 & 40.80 & 40.22\\
DORI-3B~\citep{nichols2025dori} & 12/24/36 & 15.10 & 13.67 & 10.55 & 45.31 & 45.95 & 42.48\\
Spatial-SSRL-3B~\citep{liu2026spatial} & 12/24/36 & 13.54 & 10.16 & 8.07 & 43.34 & 43.29 & 40.45\\
VST-SFT-3B~\citep{yang2025vst} & 12/24/36 & 17.97 & 15.10 & 12.50 & 46.30 & 51.45 & 44.85\\
VST-RL-3B~\citep{yang2025vst} & 12/24/36 & 16.93 & 16.28 & 11.33 & 49.71 & 48.73 & 44.21\\
Qwen3.5-27B~\citep{qwen3.5} & 12/24/36 & 14.19 & 16.41 & 19.14 & 44.97 & 44.44 & 49.65\\
SpatialLadder-3B~\citep{li2025spatialladder} & 12/24/36 & 15.62 & 11.85 & 8.85 & 50.17 & 46.47 & 43.00\\
Spatial-DISE-tuned 7B~\citep{huang2026spatialdise} & 12/24/28 & 15.10 & 9.64 & 8.07 & 41.84 & 43.00 & 42.36\\
\midrule
\rowcolor{TableBand}
\sparecoSFTL{} & 12/24/36 & 14.58 & 15.36 & 11.72 & 43.46 & 45.78 & 47.34\\
\rowcolor{TableBand}
\sparecoSFT{} & 12/24/36 & 28.12 & 33.46 & 27.47 & 58.68 & 66.55 & 64.76\\
\rowcolor{TableBand}
SpaReCo-3B-CoT (L) & 12/24/36 & 14.32 & 14.84 & 12.63 & 43.23 & 46.88 & 46.47\\
\rowcolor{TableBand}
\sparecoCoT{} & 12/24/36 & \textbf{29.56} & \underline{35.16} & \underline{32.29} & \underline{66.72} & \underline{70.89} & \textbf{70.43}\\
\rowcolor{TableBand}
\sparecoRL{} & 12/24/36 & \underline{29.43} & \textbf{35.42} & \textbf{32.68} & \textbf{67.01} & \textbf{71.01} & \underline{69.97}\\
\bottomrule
\end{tabularx}
\end{table*}

\begin{figure*}[p]
\centering
\includegraphics[width=\linewidth]{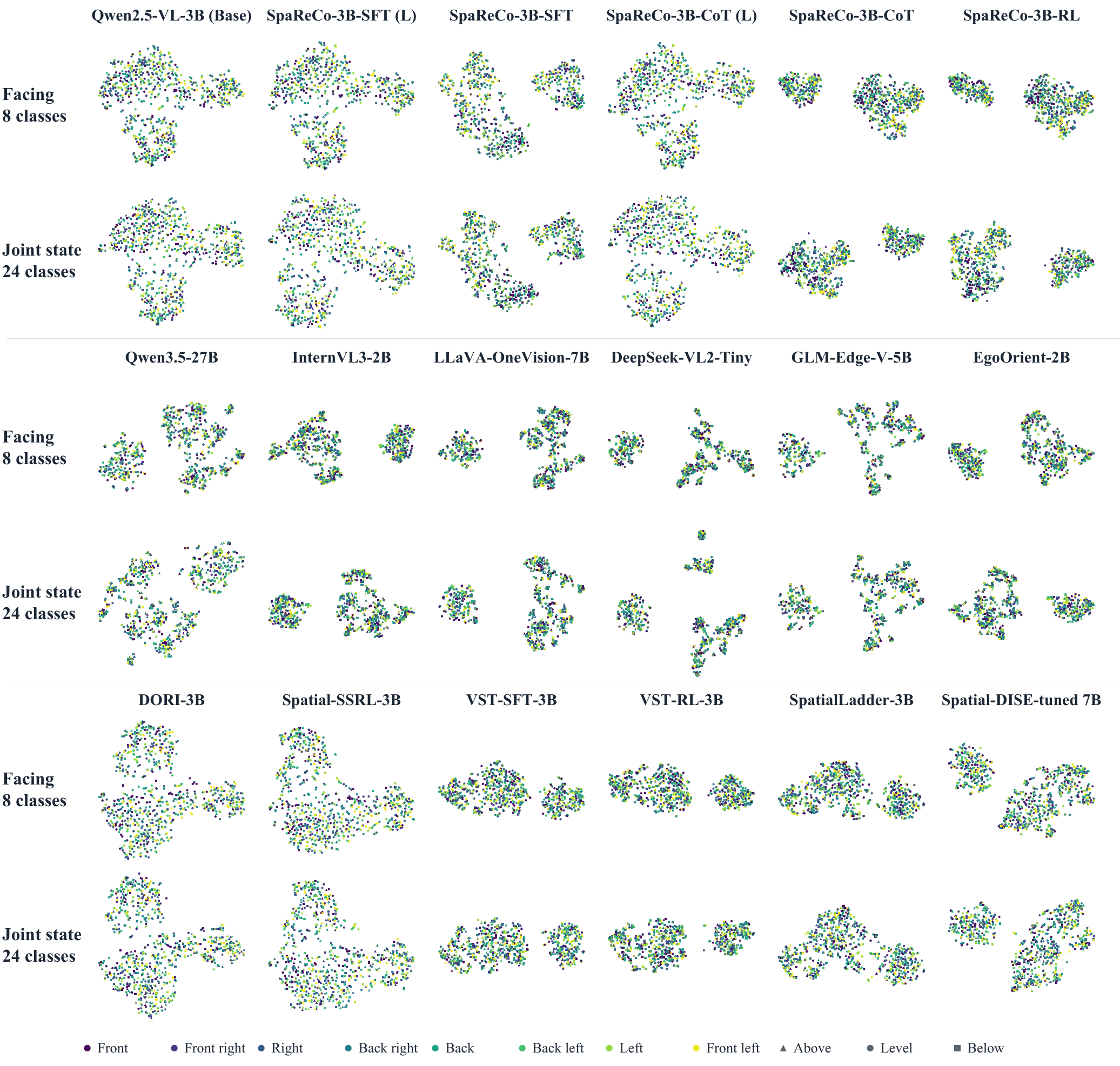}
\caption{S1 and S3 feature projections at layer 12 (layer 4 for DeepSeek-VL2-Tiny~\citep{wu2024deepseekvl2}).
S1 and S3 are projected separately using the same 768 views. Colors indicate facing; S3 marker
shapes indicate viewing band.}
\label{fig:state-probe-scatter-l12}
\end{figure*}

\begin{figure*}[p]
\centering
\includegraphics[width=\linewidth]{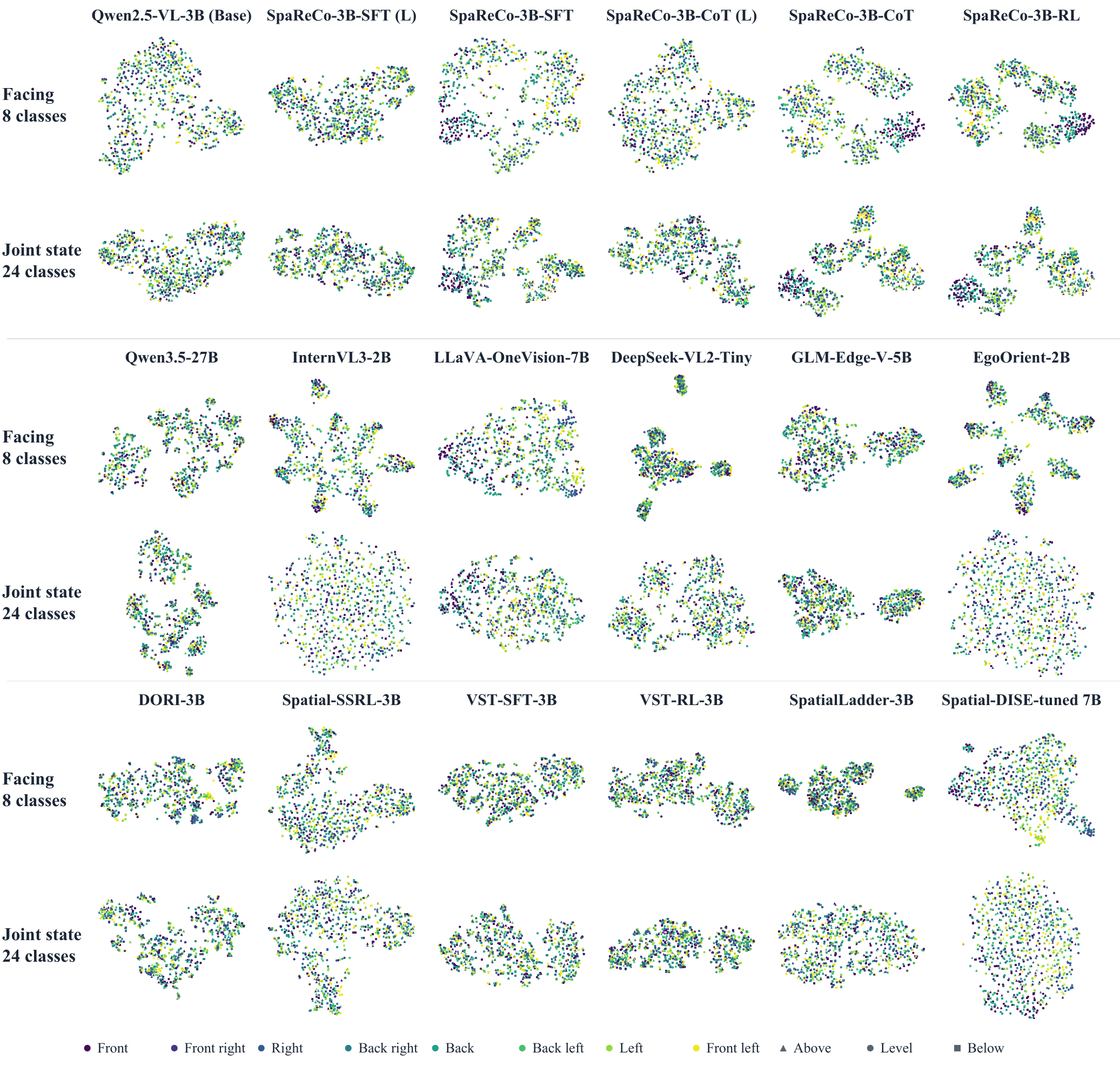}
\caption{S1 and S3 feature projections at layer 24 (layer 8 for DeepSeek-VL2-Tiny~\citep{wu2024deepseekvl2}).
S1 and S3 are projected separately using the same 768 views. Colors indicate facing; S3 marker
shapes indicate viewing band.}
\label{fig:state-probe-scatter-l24}
\end{figure*}

\begin{figure*}[p]
\centering
\includegraphics[width=\linewidth]{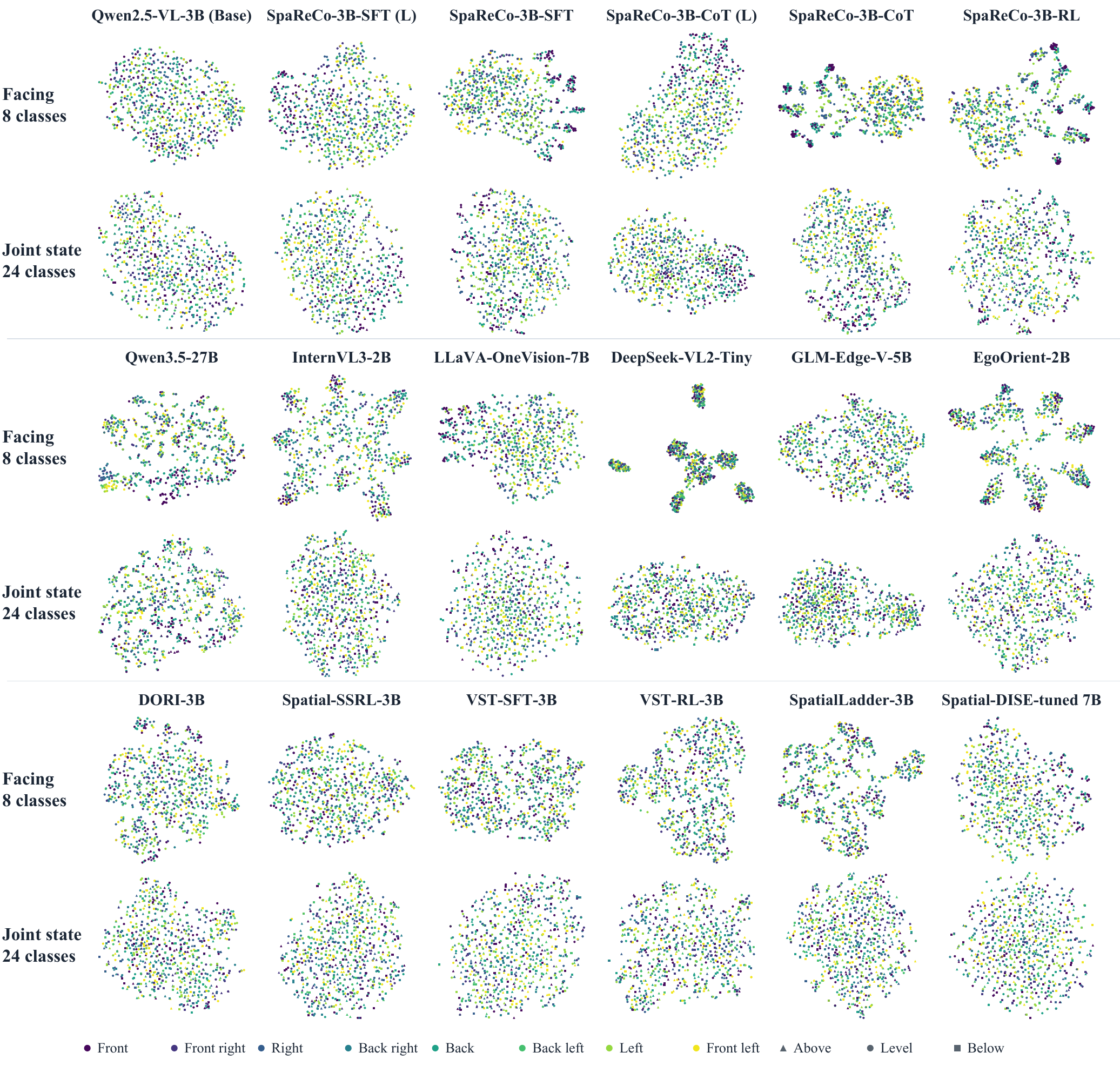}
\caption{S1 and S3 feature projections at layer 36. InternVL3-2B~\citep{zhu2025internvl3},
LLaVA-OneVision-7B~\citep{li2024llavaonevision}, EgoOrient-2B~\citep{jung2025egoorient}, and Spatial-DISE-tuned 7B~\citep{huang2026spatialdise} use layer 28;
DeepSeek-VL2-Tiny~\citep{wu2024deepseekvl2} uses layer 12. S1 and S3 are projected separately using the same 768 views.
Colors indicate facing; S3 marker shapes indicate viewing band.}
\label{fig:state-probe-scatter-l36}
\end{figure*}

\clearpage
\endgroup

\end{document}